\documentclass[11pt, a4paper, DIV=11, abstract=true, captions=tableheading, captions=besidetop]{scrartcl}

\usepackage[T1]{fontenc}
\usepackage{lmodern}
\usepackage[english]{babel}
\usepackage{graphicx}
\usepackage{amsmath,amssymb}
\usepackage{bbm}
\usepackage{booktabs,multirow,makecell,colortbl}
\usepackage{subcaption}
\AddToHook{env/captionbeside/begin}{\captionsetup{format=plain,justification=raggedright}}
\usepackage{xcolor}
\usepackage{numprint}
\npdecimalsign{.}
\usepackage{microtype}
\usepackage{csquotes}
\usepackage[backend=biber,style=authoryear,natbib=true,maxcitenames=2,maxbibnames=99,giveninits=true,uniquename=init]{biblatex}
\usepackage[hidelinks,pdfusetitle]{hyperref}
\hypersetup{pdfauthor={Florence Böttger, Tim Barz-Cech, Willy Scheibel, Jürgen Döllner}}
\usepackage{orcidlink}

\definecolor{lightgray}{gray}{0.85}
\newcommand{\heatcell}[2]{\cellcolor[rgb]{#1}#2}

\makeatletter
\newcommand{\customlabel}[2]{%
   \protected@write \@auxout {}{\string \newlabel {#1}{{#2}{\thepage}{#2}{#1}{}} }%
   \hypertarget{#1}{(#2)}
}
\makeatother

\title{An Approach and Evaluation of Visual Counterfactual Explanations Using Semantic Parts Metadata}
\author{Florence Böttger\,\orcidlink{0009-0000-1912-4749}\textsuperscript{1,*}
  \qquad Tim Barz-Cech\,\orcidlink{0000-0001-8688-2419}\textsuperscript{2}\\
  Willy Scheibel\,\orcidlink{0000-0002-7885-9857}\textsuperscript{3}
  \qquad Jürgen Döllner\,\orcidlink{0000-0002-8981-8583}\textsuperscript{3}}
\setkomafont{publishers}{\normalfont\small}
\publishers{%
  \textsuperscript{1}Point Cloud Technologies\\[.5em]
  \textsuperscript{2}Westphalian Institute for Applied Artificial Intelligence,\\
  Westphalian University of Applied Sciences\\
  \textsuperscript{3}Hasso Plattner Institute, Digital Engineering Faculty, University of Potsdam\\[.75em]
  \textsuperscript{*}Corresponding author: \href{mailto:florence.boettger@pointcloudtechnology.com}{\nolinkurl{florence.boettger@pointcloudtechnology.com}}}
\date{}

\begin{document}
\maketitle

\begin{abstract}
Counterfactual explanations are widely used to explain black-box models, with some approaches generating counterfactuals as a set of edits between two images. However, such explanations often do not guarantee coherence between the edits. We expand on an existing counterfactual creation approach by using semantic parts metadata that contains the locations of keypoints in the image. Using this metadata, we encourage counterfactuals that edit a given semantic part with other instances of that part. In a series of computational experiments on the CUB-200-2011 dataset, we determine that the proposed approach (1) decreases the number of edits by \numprint{0.1}, (2) increases the keypoint accuracy of editing between two keypoints by at least \numprint[\text{pp}]{7.3}, and (3) increases the keypoint accuracy of editing between the same keypoint by at least \numprint[\text{pp}]{17.7}. In order to evaluate the impact of the generated explanations on human perception, we perform a user study where participants are aided by the explanations in a task of distinguishing two classes. This user study found that the proposed approach performs worse than the existing one w.r.t. human perception, with a loss in accuracy of at least \numprint[\text{pp}]{6.7} and up to \numprint[\text{pp}]{31.3}. Based on the performance mismatch between the computational experiments and the user study's results, we present a critical discussion on the choice of metrics as well as the design of the experiments.

\smallskip
\noindent\textbf{Keywords:} Counterfactuals, Explainable Artificial Intelligence, Convolutional Neural Networks, Computer Vision, Semantic-Oriented Explanations
\end{abstract}
\clearpage

\section{Introduction}\label{sec:intro}

\begin{figure}
    \centering
    \includegraphics[width=1.0\textwidth]{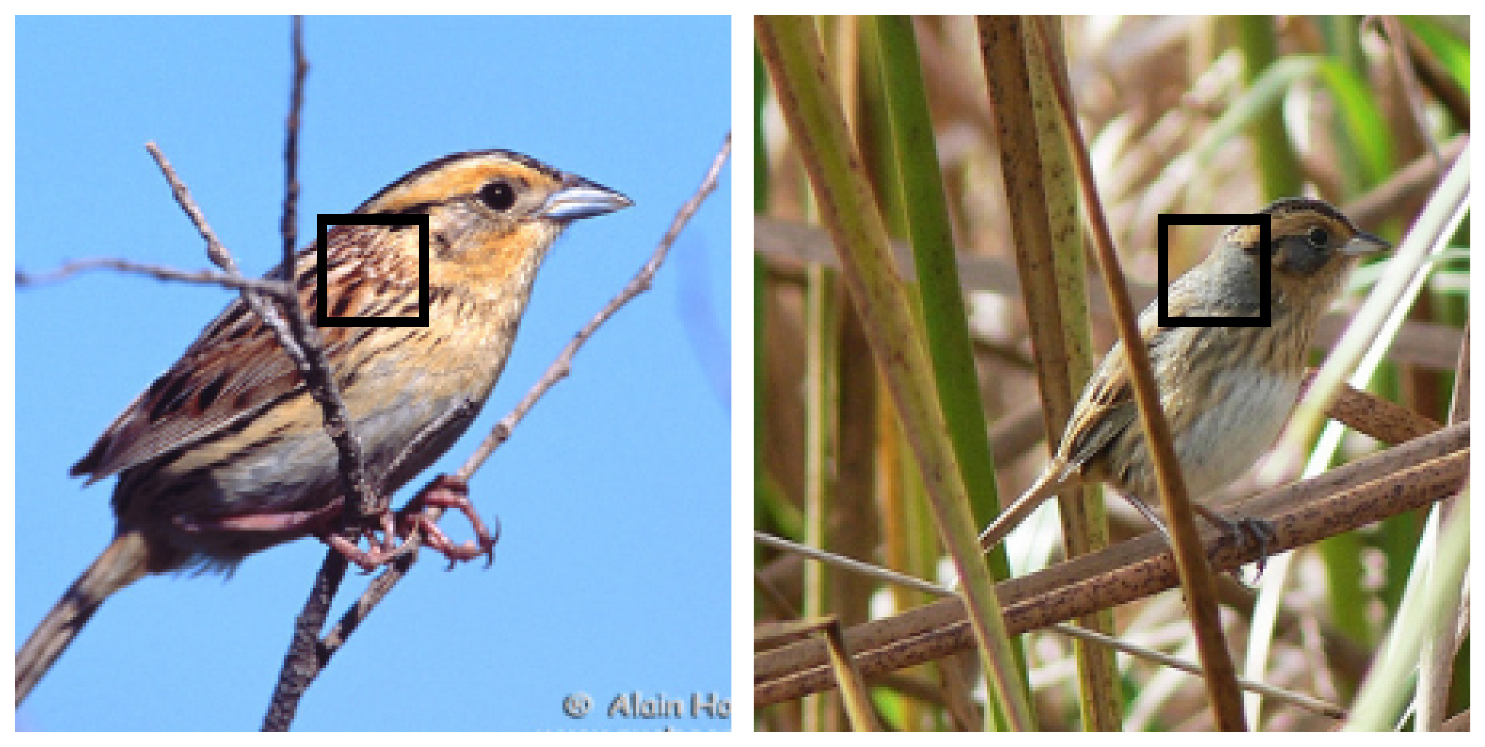}
    \caption{Examples of an image $I$ of class $c=\text{\enquote{LeConte's sparrow}}$ and another image $I'$ of class $c'=\text{\enquote{Nelson's sharp-tailed sparrow}}$ from the CUB-200-2011 dataset \citep{wah2011cub}. The highlighted areas represent a counterfactual explanation: if the highlighted area of $I$ was replaced by that of $I'$, the image would be evaluated as more likely belonging to class $c'$ according to a classifier $g$.}
    \label{fig:intro_example}
\end{figure}

Machine learning has seen a fast increase in usage in high-stakes areas such as medicine \citep{chen2021ethical}, autonomous driving \citep{schwarting2018planning}, or justice systems \citep{dressel2018accuracy}. This brings with it both ethical and legal concerns: when machine learning models are used in such areas, bias mitigation is important to ensure fairness and safety \citep{wachter2020bias,zhang2021ethics}. Outside of that scope there also exists a legal requirement for interpretability: the European Union's General Data Protection Regulation features a \enquote{right to explanation} which requires coherent explanations on data usage to be given to users when their data is used in decision-making \citep{selbst2017meaningful}. However, the black-box models which are commonly used in these areas often lack inherent explainability, which therefore necessitates post-hoc explanations of the performed decisions to abide by these requirements \citep{castelvecchi2016can,wachter2017counterfactual}. Generating such explanations is part of the field of \emph{Explainable Artificial Intelligence} (XAI). For this work, we are focusing on creating explanations by presenting particular examples of alternative decisions, known as \emph{Counterfactual Explanations}. \autoref{fig:intro_example} shows an example of such an explanation: given a classifier $g$ that distinguishes between two classes $c$ and $c'$, a counterfactual can be defined as an edit to make a query image $I$ of class $c$ appear more like class $c'$ to the model, using a distractor image $I'$ of class $c'$ to edit with. To achieve this, we are expanding on an approach proposed by \citet{goyal2019counterfactual} and expanded on by \citet{vandenhende2022making} that performs feature-based edits between the query image $I$ and the distractor image $I'$. It generates these edits via a greedy sequential search that optimizes a loss in each step. Said loss can be made up of multiple individual loss terms in a weighted sum. In the original work by \citet{goyal2019counterfactual}, the loss is comprised of a single loss term to optimize the counterfactual appearing as the distractor class $c'$. \citet{vandenhende2022making} added an additional summand to optimize semantic consistency using an auxiliary model, and in our previous work we expanded on this approach by introducing a semantic parts loss which optimizes for coherence using metadata \citep{boettger2023visual}. In \autoref{fig:intro_example}, an edit in the highlighted areas would make the query image $I$ appear more like class $c'$, which implies that the selected areas are important for the distinction between these classes.

As counterfactual explanations present direct examples of an alternative situation, they can aid in causal reasoning and comprehension for users \citep{miller2019explanation,neuberg2003causality}. To achieve this effect, however, explanations need to be coherent and therefore present realistic alternatives, as coherence is an important part of effective explanation \citep{thagard1989explanatory}. The example in \autoref{fig:intro_example} presents an alternative where the nape of the bird in image $I$ looks more like the nape of the bird in image $I'$, which can be considered a realistic alternative as it concerns the nape in both cases. However, a possible explanation that proposed an edit between different body parts, such as between the head and the tail, would not cohere with reality. As the original approach by \citet{goyal2019counterfactual} used only the model's class prediction in their loss term, their approach has no means of encouraging coherence. While \citet{vandenhende2022making} introduced a semantic consistency loss term using an auxiliary model trained to determine semantic consistency, the model is generic and thus does not take into account the particular types of body parts on a bird.

This work contributes the semantic parts loss $\mathcal{L}_p$ to the existing loss terms to take into account consistency between the classes. This loss term uses the semantic parts metadata of the dataset to encourage such edits that are performed between two feature cells that share a semantic part. Using computational experiments, we determine optimal hyperparameter configurations and compare the proposed approach to the existing approaches by \citet{goyal2019counterfactual} and \citet{vandenhende2022making} using established metrics. Thereby, the approach as well as the computational experiments extend our previous work \citep{boettger2023visual}. We contribute a user study to compare the existing approach by \citet{vandenhende2022making} with the proposed approach w.r.t. human decision-making. Because we query participants with expertise in bird identification, we are able to present insights from the field, as well as compare how experts use the counterfactual explanations in comparison to non-experts. We also provide a detailed discussion about the merits of the approach to user studies, as well as discuss the merits of the current study approach and possible approaches for future studies.

\section{Related Work}\label{sec:relatedwork}

Counterfactual explanations for machine learning models have seen widespread usage. They are widely applicable because their connection to the dataset enables them to be used across different types of data. Within the taxonomy of XAI approaches, counterfactual explanations fall into the category of post-hoc explanations, as they explain existing black-box models \citep{speith2022review}. This is in contrast to ante-hoc explainable models, also called transparent models, which are inherently understandable and thus do not require an external explanation \citep{arrieta2020explainable}. The widespread use of post-hoc explanations over ante-hoc explainable models has been criticized for the additional layer introduced in the explanation and the issues that can stem from that \citep{rudin2019stop}. However, as long as black-box models are used, post-hoc explanations are necessary to explain their outputs. Within the scope of post-hoc explanation approaches, counterfactual explanations are considered model-agnostic rather than model-specific, as the approach does not make inherent assumptions and requires no particular qualities of the model \citep{arrieta2020explainable}. As such, the approach is widely-applicable but also brings low specificity to particular aspects of models. Because counterfactual explanations explain using specific examples, they are classified as local explanations, as opposed to global explanations \citep{speith2022review}. While this means that individual explanations do not explain the whole model, it is possible to combine multiple individual explanations to still gain insight into the model as a whole \citep{van2019global}. Counterfactual explanations share common qualities with explanations by example, as both methods use the dataset to present explanations. However, counterfactual explanations perform edits on the data to present an alternative conclusion, while explanations by example use unedited dataset samples. Both methods are also sometimes used to support other methods of explanation \citep{la2023state}. There also exists overlap between the goals of counterfactual explanation approaches and adversarial attacks, as both have the goal to flip a given output. However, the aim of counterfactual explanations is to make visible the changes as opposed to adversarial attacks, which are meant to be difficult to perceive. Even so, the similarities between the approaches have raised discussion of the intent and impact of these similarities on decision-making \citep{pawelczyk2022exploring}, though said similarities have also been used in transfer tasks to use adversarial models in the creation of counterfactuals \citep{nemirovsky2020countergan}.

We distinguish between information-based counterfactual explanation and visual counterfactual explanations. For explanations on information-based datasets, \citet{mothilal2020explaining} presented a counterfactual creation engine that focused on feasibility of the edit as well as diverse explanations. \citet{gomez2020vice} presented \emph{ViCE}, a visual analytics tool which displays a counterfactual explanation for an information-based dataset, allowing user interaction to modify the conditions and thus affect the explanations. Counterfactual explanations can also be used in recommender systems: by determining which aspect of a data point would require the least change to flip the recommendation, it is possible to determine the logic behind the recommender system and improve comprehension and efficacy \citep{tan2021recommendation}. Counterfactual approaches have also found adoption in the field of visual questions answering, leading to improved causality and robustness \citep{agarwal2020causal,liang2020learning}.

Visual counterfactual explanations can be separated into pixel-space and feature-based approaches. Pixel-space approaches perform finer, pixel-level edits to make the query image $I$ resemble the distractor class $c'$ \citep{boreiko2022sparse,zemni2023octet}. \citet{jeanneret2023adversarial} used the similarity between adversarial examples and counterfactual explanations to modify existing adversarial approaches to create visual counterfactual explanations. This is contrasted with feature-based approaches, which perform coarser edits by editing whole features between query and distractor images \citep{goyal2019counterfactual,vandenhende2022making}. While feature-based approaches cannot achieve edits as detailed as those of pixel-space ones, the more limited range of possible edits and simpler process leads to a more performant approach, as well as one with a clearer connection between query and distractor images. Our approach uses feature-based counterfactuals and expands on the work done by \citet{goyal2019counterfactual} and \citet{vandenhende2022making}.

\section{Approach}\label{sec:approach}

We propose an approach that extends on the existing work by \citet{goyal2019counterfactual} and \citet{vandenhende2022making}. By using a feature grid to perform edits between a query image $I$ and a distractor image $I'$, it is possible to make the resulting counterfactual $I^*$ appear like class $c'$ of $I'$ to a classifier $g$ while also being similar to $I$. This is accomplished through a greedy sequential search which optimizes a loss term in each step. Our contribution consists of using the semantic parts metadata of the dataset in a new loss term in order to encourage coherent edits, i.e., edits between the same body parts.

\subsection{Counterfactual Loss Terms}\label{subsec:lossterms}

The approach for counterfactual creation proposed by \citet{goyal2019counterfactual} assumes that we have a so-called query image $I \in \mathcal{I}$ of a query class $c \in \mathcal{C}$, and want to create a counterfactual image $I^* \in \mathcal{I}$ that is similar to $I$ but is detected to be of distractor class $c' \in \mathcal{C}$ to a given decision network $g$. Assume there exists a feature extractor function $f: \mathcal{I} \rightarrow \mathbb{R}^{hw \times d}$ to extract features for use in the decision network, where $h$ and $w$ are the spatial dimensions of the features and $d$ the number of channels. The decision network $g: \mathbb{R}^{hw \times d} \rightarrow [0, 1]^{\left|\mathcal{C}\right|}$ predicts the likelihood of a feature matrix being of each class in $\mathcal{C}$. Let $g_c\left(f\left(I\right)\right)$ be the output that the network $g$ yields for features $f(I)$ w.r.t. class $c$. To create the counterfactual image, the approach uses a distractor image $I' \in \mathcal{I}$ of class $c'$. The counterfactual image $I^*$ is created via an edit of the features $f(I)$ and $f\left(I'\right)$: its features $f\left(I^*\right)$ consist of the original features $f(I)$ with some individual features from $f\left(I'\right)$ edited over some of the original ones. The goal is for $I^*$ to be predicted as class $c'$ by the decision network $g$. To achieve this, the features $f\left(I'\right)$ are first permuted, and then only a subset of them are applied over $f(I)$ via gating. Using a permutation matrix $P \in \mathcal{P}$, where $\mathcal{P}$ is the set of all $hw \times hw$ permutations over the feature maps, and a gating vector $\mathbf{a} \in \{0, 1\}^{hw}$, the counterfactual features $f\left(I^*\right)$ are created as such:
\begin{equation}
\label{eq:counterfactual}
    f\left(I^*\right) = \left(\mathbbm{1} - \mathbf{a}\right) \circ f(I) + \mathbf{a} \circ Pf\left(I'\right).
\end{equation}

\begin{table}[t]
    \centering
    \caption{Different types of loss terms used to calculate total loss, sorted by time of proposal \citep{boettger2023visual}.}
    \renewcommand{\arraystretch}{1.2}
    \small
    \setlength\tabcolsep{0.5em}
    \begin{tabular}{cccl} \toprule
        \textbf{Source} & \textbf{Loss} & \multicolumn{2}{c}{\textbf{Formula}} \\ \midrule
        \citet{goyal2019counterfactual} & $\mathcal{L}_c\left(I, I'\right)$ & $\displaystyle g_{c'}\left(\left(\mathbbm{1} - \mathbf{a}\right) \circ f(I) + \mathbf{a} \circ Pf\left(I'\right)\right) \hspace{0.5em}$ & \customlabel{eq:classificationloss}{T1.A} \\[1.5ex]
        \citet{vandenhende2022making} & $\mathcal{L}_s\left(u\left(I\right)_i, u\left(I'\right)_j\right)$ & $ \displaystyle \frac{\exp\left(u(I)_i \cdot u\left(I'\right)_j / \tau\right)}{\sum_{j' \in u\left(I'\right)} \exp\left(u(I)_i \cdot u\left(I'\right)_{j'} / \tau\right)} \hspace{0.5em}$ & \customlabel{eq:semanticconsistencyloss}{T1.B} \\[4.5ex]
        \citet{boettger2023visual} & $\mathcal{L}_p\left({r\left(I\right)}_i, {r\left(I'\right)}_j\right)$ & $ \displaystyle \max_{0 \le k < p} \left({r\left(I\right)}_{i, k} \cdot {r\left(I'\right)}_{j, k}\right) \hspace{0.5em}$ & \customlabel{eq:partsloss}{T1.C} \\ \bottomrule
    \end{tabular}
    \label{tab:losses}
\end{table}

However, finding values for $P$ and $\mathbf{a}$ that optimize $f\left(I^*\right)$ to maximize $g_{c'}\left(f\left(I^*\right)\right)$ while resembling $f(I)$ is a complex optimization task: in total, there are $hw \cdot hw$ possible individual edits that can be performed, and to select $k$ edits from them results in $O\left(\left(hw\right)^{2 + k}\right)$ possible choices \citep{goyal2019counterfactual}. As such, iterating over each possible counterfactual does not scale. Instead, \citet{goyal2019counterfactual} proposed a greedy sequential algorithm to find counterfactuals. This algorithm goes edit-by-edit, meaning each step consists of one element in $\mathbf{a}$ being flipped from $0$ to $1$. In each step, the single edit that maximizes $\mathcal{L}_c$ in \hyperref[eq:classificationloss]{Equation~T1.A} is performed until the prediction flips from $c$ to $c'$, that is, $g_{c'}\left(f\left(I^*\right)\right) > g_c\left(f\left(I^*\right)\right)$.

\citet{vandenhende2022making} expanded on this approach in two aspects. First, they used an auxiliary model $u: \mathcal{I} \rightarrow \mathbb{R}^{hw \times d'}$ with $d'$ as the number of channels, which optimizes semantic consistency. They proposed an additional loss term $\mathcal{L}_s$ in \hyperref[eq:semanticconsistencyloss]{Equation~T1.B} using the auxiliary model. The combined loss term then is
\begin{equation}
\label{eq:totallossvandenhende}
    \mathcal{L}^*\left(I, I'\right) = \ln \mathcal{L}_c\left(I, I'\right) + \lambda_1 \cdot \ln \mathcal{L}_s \left(\mathbf{a}^T u(I), \mathbf{a}^TPu\left(I'\right)\right),
\end{equation}
where $\lambda_1$ is a hyperparameter balancing the two losses. The goal of the greedy sequential search thus becomes optimizing $\mathcal{L}^*$. Second, they proposed a way to use multiple distractor images. In the approach by \citet{goyal2019counterfactual}, one distractor image $I'$ from the class $c'$ is chosen for counterfactual creation. As such, all edits have to come from $I'$. However, it is possible that there are few well-performing edits with $I'$ as the distractor image. As such, \citet{vandenhende2022making} proposed using $n$ distractor images to select features to edit from, which increases the total number of distractor features by a factor of $n$.

\subsection{Semantic Parts Metadata}\label{subsec:semanticparts}

\begin{figure}[tbp]
	\centering
	\includegraphics[width=1.0\linewidth]{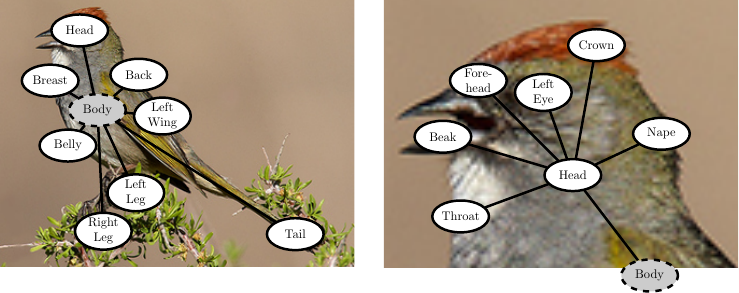}
	\caption{Approximate positions of the 15 semantic parts labeled within the CUB-200-2011 dataset using an image of the class \enquote{Green-tailed towhee} from the dataset and inspired by a figure from \citet{wah2011cub}. The parts \enquote{Right Wing} and \enquote{Right Eye} are not visible.}
	\label{fig:cubparts}
\end{figure}

The proposed approach uses semantic parts metadata, which contains information on the presence and location of a set of semantic parts in the image. Such data is usually gathered via manual annotation for each part. An example of the list of semantic parts for the CUB-200-2011 dataset \citep{wah2011cub} can be seen in \autoref{fig:cubparts}. Such metadata has been used for determining keypoint accuracy previously \citep{vandenhende2022making}, and our approach uses it to encourage explanations that perform well w.r.t. keypoint accuracy.

\subsection{Semantic Parts Loss}\label{subsec:semanticpartsloss}

Using the semantic parts information from the metadata, we expand on the previous work by \citet{goyal2019counterfactual} and \citet{vandenhende2022making}. We define a function $r: \mathcal{I} \rightarrow \{0, 1\}^{hw \times p}$, where $p$ is the number of semantic parts, and $r(I)_{i, j}$ is $1$ if and only if feature cell $i$ of image $I$ contains the location of semantic part $j$. As semantic parts are represented as points, each part is located in exactly one feature cell. Using $r$ we define the semantic parts loss $\mathcal{L}_p$ in \hyperref[eq:partsloss]{Equation~T1.C} such that for a cell $i$ on a query image $I$ and cell $j$ on a distractor image $I'$, $\mathcal{L}_p$ is 1 if and only if the cells share a semantic part. This creates a new combined loss $\mathcal{L}$ that is used in the greedy sequential search:
\begin{align}
\label{eq:totallossours}
    \mathcal{L}\left(I, I'\right) =& \ln \mathcal{L}_c\left(I, I'\right) \notag \\
    & + \lambda_1 \cdot \ln \mathcal{L}_s \left(\mathbf{a}^T u(I), \mathbf{a}^TPu\left(I'\right)\right) \notag \\
    & + \lambda_2 \cdot \mathcal{L}_p\left(\mathbf{a}^T r\left(I\right), \mathbf{a}^T P r\left(I'\right)\right),
\end{align}
where $\lambda_1$ and $\lambda_2$ are hyperparameters balancing the three losses. Each individual loss term optimizes for a different quality: the classification loss $\mathcal{L}_c$ optimizes for the network's output to be the distractor class, the semantic consistency loss $\mathcal{L}_s$ optimizes for semantic consistency using the auxiliary model $u$, and the proposed semantic parts loss $\mathcal{L}_p$ optimizes for coherence using the semantic parts metadata as a ground truth. While both $\mathcal{L}_c$ and $\mathcal{L}_p$ model semantic accuracy, they do so in distinct ways, each considering different aspects of the images. As such, the semantic parts loss is not an inherent replacement for the semantic consistency loss.

\subsection{Tolerance for Semantic Parts Loss}\label{subsec:tolerance}

\begin{figure}[tbp]
    \begin{subfigure}{0.3\textwidth}
        \centering
        \includegraphics{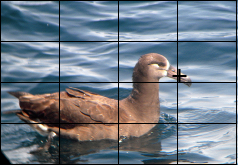}
        \caption{Image with part location.}
        \label{fig:toleranceexample}
    \end{subfigure}
    \hfill
    \begin{subfigure}{0.3\textwidth}
        \centering
        \includegraphics{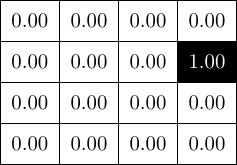}
        \caption{Matrix for $t = 0$.}
        \label{fig:toleranceold}
    \end{subfigure}
    \hfill
    \begin{subfigure}{0.3\textwidth}
        \centering
        \includegraphics{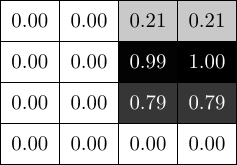}
        \caption{Matrix for $t = 1$.}
        \label{fig:tolerancenew}
    \end{subfigure}
    \par\medskip
    \caption{$4 \times 4$ feature matrices of values of $r_t$ for a given part with different tolerances \citep{boettger2023visual}.}
    \label{fig:tolerances}
\end{figure}

The semantic parts loss calculations assume that each semantic part is a point and therefore is only located in one feature cell. However, the physical body parts being represented have a physical extent and might take up more than just one cell. For example, the beak part in \autoref{fig:toleranceexample} extends beyond the single feature cell to which it is assigned. We approximate the extent of the body parts using a tolerance for this loss: let $r_t: \mathcal{I} \rightarrow [0, 1]^{hw \times p}$ for a distance tolerance $t \in \mathbb{R}_{\ge 0}$ be defined similarly to $r$, where if feature cell $i$ of image $I$ contains semantic part $j$, then ${r_t(I)}_{i, j}$ is $1$. However, if the cell does not contain the semantic part, $r_t$ is not always $0$. Instead, let $d$ then be the Euclidean distance between feature cell $i$ and semantic part $j$, and ${r_t(I)}_{i, j} = \max\left(0, 1 - \frac{d}{t}\right)$, meaning that the larger the distance between the cell and the semantic part, the lower the value of $r_t$. An example of how this affects the specific values can be seen in \autoref{fig:toleranceold} and \autoref{fig:tolerancenew}. We set $r_0 = r$ to avoid division by $0$, as the definition of $r$ aligns with $\lim_{t \to 0} r_t$. By using $r_t$ instead of $r$ in \hyperref[eq:partsloss]{Equation~T1.C}, the result $\mathcal{L}_p$ is in $[0, 1]$ as opposed to a binary result in $\{0, 1\}$. $\mathcal{L}_p$ is larger if the edited feature cells are closer to the locations of a shared semantic part. This loss term is then used in \autoref{eq:totallossours} for an adapted greedy sequential search that contains the additional hyperparameter $t$ for the distance tolerance.

\section{Computational Experiments}\label{sec:computationalexperiments}

Our work builds on the existing approaches by \citet{goyal2019counterfactual} and \citet{vandenhende2022making}\footnote{\href{https://github.com/facebookresearch/visual-counterfactuals}{https://github.com/facebookresearch/visual-counterfactuals}}, as well as our previous work \citep{boettger2023visual}. To implement the approach, we perform a set of computational experiments on the CUB-200-2011 dataset \citep{wah2011cub}. This dataset contains \numprint{11788} images, each depicting a bird from \numprint{200} bird species. The dataset designates \numprint{5794} of these images as testing images and the rest as training images. We use the set of training images for our computational experiments. Additionally, the dataset contains semantic parts metadata: for each image, the dataset contains the location for each of 15 semantic parts if they are present. The set of semantic parts for this dataset is shown in \autoref{fig:cubparts}. This metadata was created through manual annotation and is necessary for the semantic parts loss $\mathcal{L}_p$. The CUB-200-2011 dataset has been widely used in visual applications of machine learning, such as image captioning \citep{hendricks2016generating} or generating additional training samples \citep{yun2019cutmix}. For the implementation, the images are each of size $224 \times 224$ and are separated into a feature cell grid of size $7 \times 7$. The values chosen are based on previous work by \citet{vandenhende2022making}. Using the greedy sequential search algorithm with the loss term from \autoref{eq:totallossours}, we optimize the performance for our approach and compare it with the state of the art. For parity, we use the same pretrained VGG-16 \citep{simonyan2015vgg} and ResNet-50 \citep{he2016resnet} networks as in the previous work. The proposed implementation\footnote{\href{https://github.com/florenceboettger/visual-counterfactuals}{https://github.com/florenceboettger/visual-counterfactuals}} uses parallel computing across four servers, using \numprint[GiB]{512} RAM each, using the \emph{Slurm} workload manager \citep{yoo2003slurm}.

\subsection{Computational Experiments Setup}\label{subsec:computationalsetup}

In order to be able to optimize results from the experiments, we define a set of hyperparameters. We keep the weight hyperparameter $\lambda_1$ from the existing work by \citet{vandenhende2022making}. The temperature hyperparameter $\tau$ that was used by them is set to a fixed value of $\tau = 0.1$, which was shown to be the best-performing value in their work. In addition to $\lambda_1$, we introduce three additional hyperparameters: $\lambda_2$ is a weight hyperparameter for the semantic parts loss as per \autoref{eq:totallossours}, $t$ is the distance tolerance to express the true size of semantic parts, and $s$ is a hyperparameter setting whether to simplify the list of semantic parts seen in \autoref{fig:cubparts} to merge the parts around the head. Their particular value ranges can be seen in \autoref{tab:hyperparams}, with the ranges being chosen from preliminary experiments to contain local maxima; e.g., $\lambda_2$ maximized metrics at its maximum value for smaller ranges. The hyperparameter $s$ was presented by us in \citet{boettger2023visual}.

\begin{table*}[t]
    \centering
    \caption{Hyperparameters used for optimization and their value ranges.}
    \begin{tabular}{rll} \toprule
        \textbf{Symbol} & \textbf{Name} & \textbf{Range} \\ \midrule
        $\lambda_1$ & Weight for Semantic Consistency Loss $\mathcal{L}_s$ & $[0, 2]$ \\
        $\lambda_2$ & Weight for Semantic Parts Loss $\mathcal{L}_p$ & $[0, 10]$ \\
        $t$ & Distance Tolerance for Semantic Parts Loss $\mathcal{L}_p$ & $[0, 3]$ \\
        $s$ & Simplify Semantic Parts & $\{\text{True},\ \text{False}\}$ \\ \bottomrule
    \end{tabular}
    \label{tab:hyperparams}
\end{table*}

We expand on the set of metrics from the previous work by \citet{goyal2019counterfactual} and \citet{vandenhende2022making}: we use the average number of edits, as well as keypoint accuracy. The average number of edits $E$ is
\begin{equation}
\label{eq:edits}
    E = \frac{\sum_{I \in \mathcal{I}} E_I}{\left|\mathcal{I}\right|},
\end{equation}
where $\left|\mathcal{I}\right|$ is the total number of images in the dataset and $E_I$ the total number of edits to flip the predicted class of image $I$. This metric has been used previously by \citet{goyal2019counterfactual} and \citet{vandenhende2022making}. Explanations that use fewer edits are more coherent, as more edits lead to less connection to the query image, thereby taking additional steps in the explanation and reducing coherence \citep{thagard1989explanatory}.

The keypoint (KP) metrics were used by \citet{vandenhende2022making} and measure accuracy of the edits w.r.t. the semantic part locations. This metric is split into near-KP and same-KP accuracy: let an edit be defined by its query cell $i$ and its distractor cell $j$ for images $I$ and $I'$. Then the near-KP accuracy $KP_N(i, j): \mathbb{N} \times \mathbb{N} \rightarrow \{0, 0.5, 1\}$ of that edit is defined by whether the cells of the edit contain any semantic part or not:
\begin{align}
\label{eq:nearkp}
    KP_N(i, j) &= \frac{1}{2} \cdot \mathbbm{1}\left(\bigcup_{k=0}^{p - 1}r(I)_{i, k} = 1\right) + \frac{1}{2} \cdot \mathbbm{1}\left(\bigcup_{k=0}^{p - 1}r\left(I'\right)_{j, k} = 1\right),
\end{align}
where $\mathbbm{1}(b)$ equals $1$ if $b$ is true and $0$ otherwise. As such, $KP_N(i, j)$ is $0$ if none of the edit cells contain a semantic part, $0.5$ if exactly one of them does, and $1$ if both do. The same-KP accuracy $KP_S(i, j): \mathbb{N} \times \mathbb{N} \rightarrow \{0, 1\}$ of a single edit is a stricter metric that equals $1$ if and only if both cells of the edit share the same semantic part:
\begin{align}
\label{eq:samekp}
    KP_S(i, j) &= \mathbbm{1}\left(\bigcup_{k=0}^{p - 1} r(I)_{i, k} = r\left(I'\right)_{j, k} = 1\right).
\end{align}

These single-edit metrics can be extended to all edits in one of two ways: either by only considering the single first edit of each image and averaging those, or by taking the average of all edits. As previous user studies by \citet{vandenhende2022making} only displayed the first edit for user studies, the single-edit accuracy over the first edits is important to consider in addition to the all-edits accuracy over all edits. The combination of near-KP or same-KP and single-edit or all-edits metrics yields four distinct KP metrics: the single-edit near-KP accuracy $KP_{S, N}$, the single-edit same-KP accuracy $KP_{S, S}$, the all-edits near-KP accuracy $KP_{A, N}$, and the all-edits same-KP accuracy $KP_{A, S}$.

In order to determine which particular type of KP metric to optimize for, we first consider the Spearman correlation between each pair of metrics \citep{hauke2011comparison,spearman1904correlation}. Note that we use $-E$ instead of $E$ when discussing correlation, as we want to minimize $E$ while maximizing the KP metrics. By correlating with $-E$ instead, the goal is to maximize each hyperparameter. If two metrics heavily correlate, that is an indication that optimizing for one metric might also optimize for the other, leading to less of an impact from optimizing for both metrics. Initial testing found strong correlation between each of the KP metrics, as seen in \autoref{tab:metrics-correlation} and \autoref{tab:metrics-pvalue}, whereas the average number of edits $E$ has a negative correlation with all except one of the KP metrics. This indicates that by only directly optimizing for $E$ and one of the KP metrics, the results likely also perform well w.r.t. the other KP metrics. From among the KP metrics we use the same-KP metric over all edits $KP_{A, S}$, as this metric has the lowest overall average and median results among the KP metrics, as seen in \autoref{tab:metrics-average}. By optimizing for a stricter metric with overall lower results, there is more room to improve, as slight increments over the other KP metrics can be more noticeable in the $KP_{A, S}$ metric. As such, the metrics used for optimization are $E$ and $KP_{A, S}$, which will henceforth be labeled as $KP$.

\begin{table*}[t]
    \centering
    \caption{Spearman correlation $r$ between different metrics over initial testing using VGG-16 and 400 iterations. Note that $-E$ is used in place of $E$ for clarity, as we want to minimize $E$ while maximizing the $KP$ values \citep{boettger2023visual}.}
    \setlength{\tabcolsep}{6pt}%
    \renewcommand{\arraystretch}{1.6}%

    \begin{tabular}{rrrrrrc}
        \multicolumn{1}{c}{\strut} & \multicolumn{1}{c}{$-E$} & \multicolumn{1}{c}{$KP_{S, N}$} & \multicolumn{1}{c}{$KP_{S, S}$} & \multicolumn{1}{c}{$KP_{A, N}$} & \multicolumn{1}{c}{$KP_{A, S}$} & \multicolumn{1}{c}{} \\
        \strut $-E$ & \heatcell{0.8436,0.18944,0.15356}{$1.00$} & \heatcell{0.77899,0.88748,0.93604}{$-0.44$} & \heatcell{0.63037,0.78966,0.88148}{$-0.60$} & \heatcell{0.99988,0.99655,0.74379}{$0.01$} & \heatcell{0.90503,0.96323,0.92363}{$-0.26$} & \multirow{5}{*}{\includegraphics{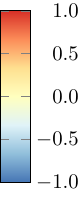}} \\
        \strut $KP_{S, N}$ & \heatcell{0.77899,0.88748,0.93604}{$-0.44$} & \heatcell{0.8436,0.18944,0.15356}{$1.00$} & \heatcell{0.89146,0.30972,0.21826}{$0.89$} & \heatcell{0.90453,0.34251,0.23589}{$0.86$} & \heatcell{0.88275,0.28786,0.20648}{$0.91$} &  \\
        \strut $KP_{S, S}$ & \heatcell{0.63037,0.78966,0.88148}{$-0.60$} & \heatcell{0.89146,0.30972,0.21826}{$0.89$} & \heatcell{0.8436,0.18944,0.15356}{$1.00$} & \heatcell{0.98842,0.56032,0.35391}{$0.66$} & \heatcell{0.88712,0.29878,0.21236}{$0.90$} &  \\
        \strut $KP_{A, N}$ & \heatcell{0.99988,0.99655,0.74379}{$0.01$} & \heatcell{0.90453,0.34251,0.23589}{$0.86$} & \heatcell{0.98842,0.56032,0.35391}{$0.66$} & \heatcell{0.8436,0.18944,0.15356}{$1.00$} & \heatcell{0.89146,0.30972,0.21826}{$0.89$} &  \\
        \strut $KP_{A, S}$ & \heatcell{0.90503,0.96323,0.92363}{$-0.26$} & \heatcell{0.88275,0.28786,0.20648}{$0.91$} & \heatcell{0.88712,0.29878,0.21236}{$0.90$} & \heatcell{0.89146,0.30972,0.21826}{$0.89$} & \heatcell{0.8436,0.18944,0.15356}{$1.00$} &  \\
    \end{tabular}
    \label{tab:metrics-correlation}
\end{table*}

\begin{table*}[t]
    \centering
    \caption{$p$-values of the Spearman correlation $r$ between different metrics over initial testing using VGG-16 and 400 iterations. Note that $-E$ is used in place of $E$ for clarity, as we want to minimize $E$ while maximizing the $KP$ values.}
    \setlength{\tabcolsep}{6pt}%
    \renewcommand{\arraystretch}{1.6}%

    \begin{tabular}{rrrrrrc}
        \multicolumn{1}{c}{\strut} & \multicolumn{1}{c}{$-E$} & \multicolumn{1}{c}{$KP_{S, N}$} & \multicolumn{1}{c}{$KP_{S, S}$} & \multicolumn{1}{c}{$KP_{A, N}$} & \multicolumn{1}{c}{$KP_{A, S}$} & \multicolumn{1}{c}{} \\
        \strut $-E$ & \heatcell{0.00392,0.39217,0.31374}{\strut$0.0$\%} & \heatcell{0.00394,0.39282,0.31508}{$<$ \strut$0.1$\%} & \heatcell{0.00394,0.39282,0.31508}{$<$ \strut$0.1$\%} & \heatcell{0.75563,0.791,0.88623}{\strut$77.3$\%} & \heatcell{0.00394,0.39282,0.31508}{$<$ \strut$0.1$\%} & \multirow{5}{*}{\includegraphics{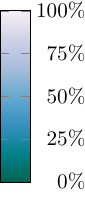}} \\
        \strut $KP_{S, N}$ & \heatcell{0.00394,0.39282,0.31508}{$<$ \strut$0.1$\%} & \heatcell{0.00392,0.39217,0.31374}{\strut$0.0$\%} & \heatcell{0.00394,0.39282,0.31508}{$<$ \strut$0.1$\%} & \heatcell{0.00394,0.39282,0.31508}{$<$ \strut$0.1$\%} & \heatcell{0.00394,0.39282,0.31508}{$<$ \strut$0.1$\%} &  \\
        \strut $KP_{S, S}$ & \heatcell{0.00394,0.39282,0.31508}{$<$ \strut$0.1$\%} & \heatcell{0.00394,0.39282,0.31508}{$<$ \strut$0.1$\%} & \heatcell{0.00392,0.39217,0.31374}{\strut$0.0$\%} & \heatcell{0.00394,0.39282,0.31508}{$<$ \strut$0.1$\%} & \heatcell{0.00394,0.39282,0.31508}{$<$ \strut$0.1$\%} &  \\
        \strut $KP_{A, N}$ & \heatcell{0.75563,0.791,0.88623}{\strut$77.3$\%} & \heatcell{0.00394,0.39282,0.31508}{$<$ \strut$0.1$\%} & \heatcell{0.00394,0.39282,0.31508}{$<$ \strut$0.1$\%} & \heatcell{0.00392,0.39217,0.31374}{\strut$0.0$\%} & \heatcell{0.00394,0.39282,0.31508}{$<$ \strut$0.1$\%} &  \\
        \strut $KP_{A, S}$ & \heatcell{0.00394,0.39282,0.31508}{$<$ \strut$0.1$\%} & \heatcell{0.00394,0.39282,0.31508}{$<$ \strut$0.1$\%} & \heatcell{0.00394,0.39282,0.31508}{$<$ \strut$0.1$\%} & \heatcell{0.00394,0.39282,0.31508}{$<$ \strut$0.1$\%} & \heatcell{0.00392,0.39217,0.31374}{\strut$0.0$\%} &  \\
    \end{tabular}
    \label{tab:metrics-pvalue}
\end{table*}

\begin{table*}[t]
    \setlength{\tabcolsep}{12pt}
    \centering
    \caption{Average and median of each metric over initial testing using VGG-16 and 400 iterations.}
    \begin{tabular}{lcc} \toprule
        & \multicolumn{1}{c}{\textbf{Average}} & \multicolumn{1}{c}{\textbf{Median}} \\ \midrule
        $E$ & 4.50 & 4.26 \\
        \rowcolor{lightgray} $KP_{S, N}$ & 0.92 & 0.92 \\
        $KP_{S, S}$ & 0.70 & 0.70 \\
        \rowcolor{lightgray} $KP_{A, N}$ & 0.87 & 0.88 \\
        $KP_{A, S}$ & 0.65 & 0.64 \\ \bottomrule
    \end{tabular}
    \label{tab:metrics-average}
\end{table*}

\subsection{Computational Experiments Results}\label{subsec:computationalresults}

In order to determine the merit of the proposed approach, we perform three computational experiments. Computational experiment 1 applies the proposed approach with the goal of determining which hyperparameters are viable to optimize the selected metrics. Computational experiment 2 determines an optimal set of values for the viable hyperparameters to optimize the metrics. Computational experiment 3 is a comparison experiment in which we evaluate the proposed approach in relation to the existing approaches by \citet{goyal2019counterfactual} and \citet{vandenhende2022making} and their results. In order to perform hyperparameter optimization, we use the \emph{Optuna} optimization framework \citep{akiba2019optuna} to wrap an optimizable function around the existing code and use a tree-structured Parzen estimator \citep{bergstra2011tpe} as the optimization algorithm.

\begin{table*}[t]
    \centering
    \caption{Spearman correlations $r$ and related $p$-values between the hyperparameters and the optimization metrics over computational experiment 1 using VGG-16. The correlation with $-E$ is used as the goal is to minimize that value. The left color scale is for correlation, the right one for $p$-values \citep{boettger2023visual}.}
    \setlength{\tabcolsep}{6pt}%
    \renewcommand{\arraystretch}{1.6}%

    \begin{tabular}{rrrccrrr}
        \multicolumn{1}{c}{\strut} & \multicolumn{1}{c}{$r_{KP}$} & \multicolumn{1}{c}{$p(r_{KP})$} & \multicolumn{1}{c}{} & \multicolumn{1}{c}{} & \multicolumn{1}{c}{\strut} & \multicolumn{1}{c}{$r_{-E}$} & \multicolumn{1}{c}{$p(r_{-E})$} \\
        \strut $\lambda _1$ & \heatcell{0.98886,0.99568,0.76949}{$-0.03$} & \heatcell{0.49535,0.69176,0.82916}{\strut$56.2$\%} & \multirow{4}{*}{\includegraphics{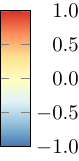}} & \multirow{4}{*}{\includegraphics{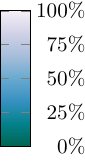}} & \strut $\lambda _1$ & \heatcell{0.35101,0.53711,0.74715}{$-0.91$} & \heatcell{0.00394,0.39282,0.31508}{$<$ \strut$0.1$\%} \\
        \strut $\lambda _2$ & \heatcell{0.99287,0.74576,0.47679}{$0.47$} & \heatcell{0.00394,0.39282,0.31508}{$<$ \strut$0.1$\%} &  &  & \strut $\lambda _2$ & \heatcell{0.93054,0.97311,0.87672}{$-0.19$} & \heatcell{0.00394,0.39282,0.31508}{$<$ \strut$0.1$\%} \\
        \strut $t$ & \heatcell{0.55653,0.73724,0.8526}{$-0.68$} & \heatcell{0.00394,0.39282,0.31508}{$<$ \strut$0.1$\%} &  &  & \strut $t$ & \heatcell{0.9957,0.86287,0.55438}{$0.35$} & \heatcell{0.00394,0.39282,0.31508}{$<$ \strut$0.1$\%} \\
        \strut $s$ & \heatcell{0.91231,0.96605,0.91023}{$-0.24$} & \heatcell{0.00394,0.39282,0.31508}{$<$ \strut$0.1$\%} &  &  & \strut $s$ & \heatcell{0.97063,0.98863,0.803}{$-0.08$} & \heatcell{0.00629,0.46101,0.45148}{\strut$10.1$\%} \\
    \end{tabular}
    \label{tab:initial_correlation}
\end{table*}

Computational experiment 1 focuses on determining hyperparameter viability. As such, each of the hyperparameters in \autoref{tab:hyperparams} is used for optimization, with the optimization algorithm running for 400 iterations through the entire testing dataset using the VGG-16 model. Afterwards, we determine the Spearman correlation between each hyperparameter-metric pair, as well as the respective $p$-value. A hyperparameter is \emph{viable} if it positively correlates with at least one of the metrics, as a hyperparameter that only negatively or insignificantly correlates with both metrics shows no indication of performing well. We find that both the weight $\lambda_1$ for the semantic consistency loss $\mathcal{L}_s$ and the simplification hyperparameter $s$ are not viable, as seen in \autoref{tab:initial_correlation}. $\lambda_1$ has low correlation with $KP$ while having a strong negative correlation with $-E$, and $s$ has a negative correlation with $KP$ and low correlation with $-E$. The weight $\lambda_2$ for the semantic parts loss $\mathcal{L}_p$ and the distance tolerance $t$, however, each positively correlate with one of the metrics: $\lambda_2$ correlates positively with $KP$, while $t$ correlates positively with $-E$. Based on this data, we determine that $\lambda_2$ and $t$ are viable hyperparameter candidates, while the others do not show a correlation with positive metrics performance and are therefore not used for further experiments.

\begin{table*}[t]
    \centering
    \caption{Spearman correlation and related $p$-values between the hyperparameters and the optimization metrics over computational experiment 2 using VGG-16. The correlation with $-E$ is used as the goal is to minimize that value. The left color scale is for correlation, the right one for $p$-values \citep{boettger2023visual}.}
    \setlength{\tabcolsep}{6pt}%
    \renewcommand{\arraystretch}{1.7}%

    \begin{tabular}{rrrccrrr}
        \multicolumn{1}{c}{\strut} & \multicolumn{1}{c}{$r_{KP}$} & \multicolumn{1}{c}{$p(r_{KP})$} & \multicolumn{1}{c}{} & \multicolumn{1}{c}{} & \multicolumn{1}{c}{\strut} & \multicolumn{1}{c}{$r_{-E}$} & \multicolumn{1}{c}{$p(r_{-E})$} \\
        \strut $\lambda _2$ & \heatcell{0.94368,0.44093,0.2888}{$0.77$} & \heatcell{0.00394,0.39282,0.31508}{$<$ \strut$0.1$\%} & \multirow{2}{*}{\includegraphics{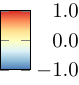}} & \multirow{2}{*}{\includegraphics{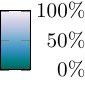}} & \strut $\lambda _2$ & \heatcell{0.43143,0.61542,0.7884}{$-0.82$} & \heatcell{0.00394,0.39282,0.31508}{$<$ \strut$0.1$\%} \\
        \strut $t$ & \heatcell{0.65825,0.808,0.89171}{$-0.57$} & \heatcell{0.00394,0.39282,0.31508}{$<$ \strut$0.1$\%} &  &  & \strut $t$ & \heatcell{0.99265,0.736,0.47032}{$0.48$} & \heatcell{0.00394,0.39282,0.31508}{$<$ \strut$0.1$\%} \\
    \end{tabular}
    \label{tab:vgg_correlation}
\end{table*}

\begin{figure}[tbp]
    \centering
    \includegraphics[width=0.68\linewidth]{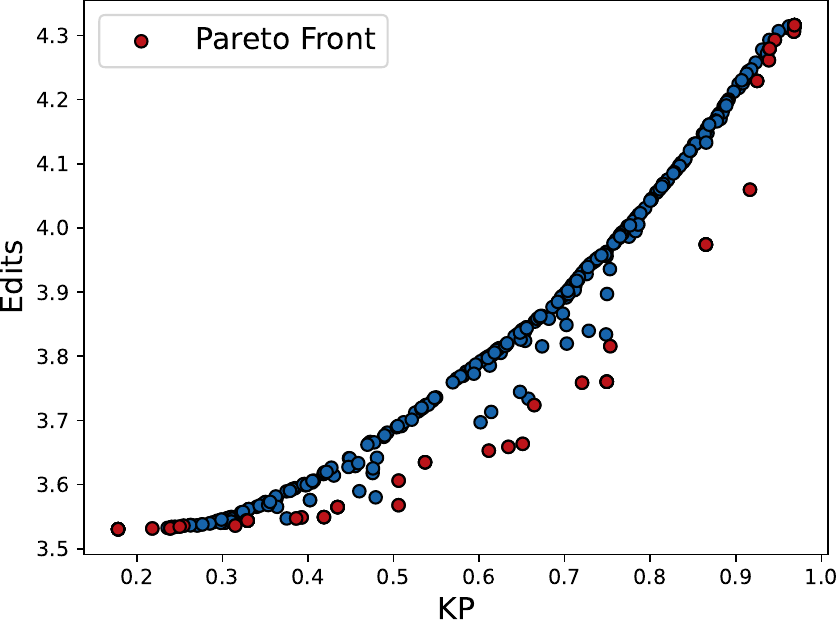}
    \caption{Scatter plot of all 400 iterations from computational experiment 2 using VGG-16. The Pareto front is highlighted in red \citep{boettger2023visual}.}
    \label{fig:vgg}
\end{figure}

Computational experiment 2 determines the impact of the chosen hyperparameters $\lambda_2$ and $t$ without the other two hyperparameters. Before beginning the optimization, we queue up preset iterations for hyperparameter configurations $\lambda_2 = 0,\ t = 0$ and $\lambda_2 = 10,\ t = 0$ in order to explore the edges of the value range and gather data for the two most extreme parameter settings: the first one optimizes for $E$, the second one optimizes for $KP$. Additionally, by queueing up $\lambda_2 = 0$, i.e., no influence for $\mathcal{L}_p$, we include ablation in the optimization. We then perform 400 iterations through the dataset using the VGG-16 model, and evaluation of the correlations in \autoref{tab:vgg_correlation} shows that each of the two remaining hyperparameters positively correlates with one of the metrics, while having negative correlation with the other. The correlations are overall greater than the respective ones from computational experiment 1. \autoref{fig:vgg} shows a scatter plot of these iterations, with the Pareto front of optimal results highlighted in red. In order to perform the qualitative comparisons of computational experiment 3, a specific hyperparameter configutation from computational experiment 2 has to be chosen. While none of the configurations on the Pareto front are more optimal than any of the other configurations on it, we use $\lambda_2 = 0.51,\ t = 0.09$ for this experiment, as it outperforms the existing results by \citet{vandenhende2022making} over both metrics. Additionally, it gives significant weight to the semantic parts loss $\mathcal{L}_p$, thus yielding new results.

\begin{figure}[tbp]
    \begin{captionbeside}{Scatter plot of 400 iterations from computational experiment 2 using VGG-16 (blue) and scatter plot of all 18 grid search samples from \citet{vandenhende2022making} (orange) \citep{boettger2023visual}.}[r]
        \raisebox{\dimexpr\fontcharht\font`X-\height\relax}{\includegraphics[width=0.6\linewidth]{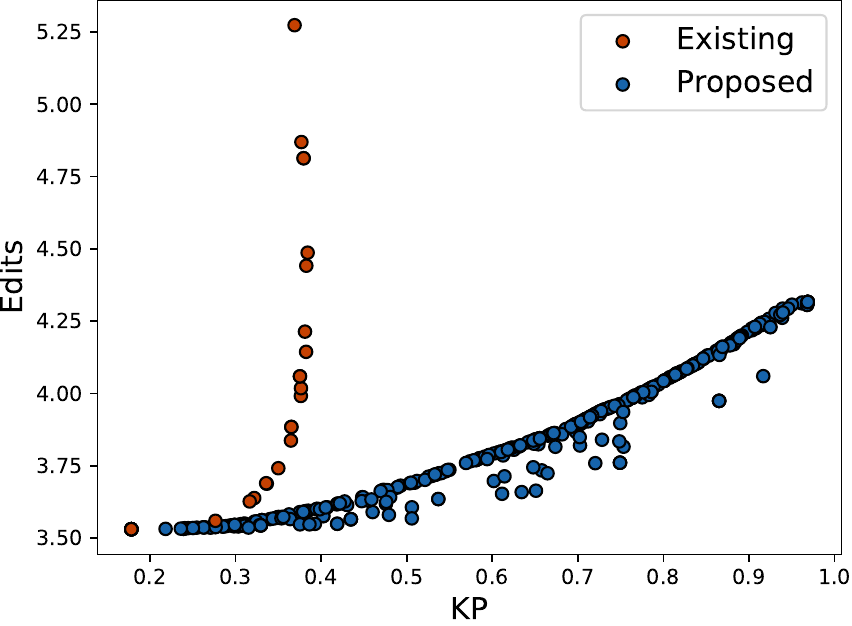}}
    \end{captionbeside}
    \label{fig:vgg_compare_vandenhende}
\end{figure}

In computational experiment 3, we compare the results of the proposed approach with the existing work by \citet{goyal2019counterfactual} and \citet{vandenhende2022making}. As part of this, we replicate the grid search optimization that they used to optimize their hyperparameters for the semantic consistency loss, $\lambda_1$ and $\tau$. As they performed the grid search without using their other contributions such as multiple distractor images, we replicate their grid search with those contributions in order to provide a fair comparison. It is infeasible to replicate their setup, and there are small differences in implementation. However, a comparison with their reported results yields a difference only in the $KP_{A, N}$ metric, which has a value of $71.9\%$ in our replication, but $72.0\%$ in the original experiment. As such, while our replication experiment is not a perfect replica, it is very close to the original, with a difference of only \numprint[\text{pp}]{0.1} in a single metric. These slight differences are likely due to the proposed approach capping the number of edits per image at 10 to preserve runtime on very samples with a high number of edits, while the existing approach has no such bound. A visual representation of both the proposed and existing optimizations in \autoref{fig:vgg_compare_vandenhende} shows that the Pareto front of the proposed approach performs better than the optimization results of the existing work. Notably, the bottom left sample represents both $\lambda_1 = 0$ for the existing approach and $\lambda_2 = 0$ for the proposed approach, both of which leave only the classification loss $\mathcal{L}_c$ within the total loss term $\mathcal{L}$ or $\mathcal{L}^*$, thus being equivalent to one another.

\begin{table*}[t]
    \setlength{\tabcolsep}{6pt}
    \renewcommand{\arraystretch}{1.1}
    \centering
    \small
    \caption{Comparison of all metrics between \citet{goyal2019counterfactual}, \citet{vandenhende2022making}, and our proposed implementation \citep{boettger2023visual} on a VGG-16 network. $KP$ are given in $\%$. For the proposed approach, both a balanced set of hyperparameters with $\lambda_2 = 0.51,\ t = 0.09$ as well as a $KP$-optimizing set of hyperparameters at $\lambda_2 = 10,\ t = 0$ are listed. The best results for each metric are bolded \citep{boettger2023visual}.}
    \begin{tabular}{rrrrrr} \toprule
         & \multicolumn{1}{c}{$E$} & \multicolumn{1}{c}{$KP_{S, N}$} & \multicolumn{1}{c}{$KP_{S, S}$} & \multicolumn{1}{c}{$KP_{A, N}$} & \multicolumn{1}{c}{$KP_{A, S}$} \\ \midrule
         \citet{goyal2019counterfactual} & $5.5$ & $67.8$ & $17.2$ & $54.6$ & $8.3$ \\
         \rowcolor{lightgray} \citet{goyal2019counterfactual} (Multiple Distractors) & $\mathbf{3.5}$ & $75.3$ & $24.2$ & $70.4$ & $17.8$ \\
         \citet{vandenhende2022making} & $3.8$ & $78.1$ & $41.0$ & $71.9$ & $36.5$ \\
         \rowcolor{lightgray} \citet{boettger2023visual} & $3.7$ & $85.4$ & $58.7$ & $83.7$ & $61.1$ \\
         \citet{boettger2023visual} (KP-optimized) & $4.3$ & $\mathbf{100.0}$ & $\mathbf{100.0}$ & $\mathbf{97.7}$ & $\mathbf{96.9}$ \\ \bottomrule
    \end{tabular}
    \label{tab:compare}
\end{table*}

When comparing the proposed approach's results with the existing work in \autoref{tab:compare}, we observe that our approach consistently outperforms the existing approaches by \citet{goyal2019counterfactual} and \citet{vandenhende2022making}, particularly on the KP metrics. The comparison also includes a variant of the approach by \citet{goyal2019counterfactual} with the additional contributions that were implemented by \citet{vandenhende2022making}, such as multiple distractor images. This variant is equivalent to $\lambda_1 = \lambda_2 = 0$ on the new approaches, meaning that the total loss only consists of the classification loss $\mathcal{L}_c$. This variant performs better than the original approach by \citet{goyal2019counterfactual} and minimizes $E$ among all approaches. However, it performs the worst out of all other approaches w.r.t. the KP metrics. Additionally, we also compare with the hyperparameter configuration $\lambda_2 = 10,\ t = 0$ on the proposed approach, which optimizes the KP metrics but also yields a higher $E$ and thus does not perform strictly better than the existing approach by \citet{vandenhende2022making}.

\section{User Study}\label{sec:userstudy}

While the computational experiments yield quantitative measurements of the metrics, a user study is necessary to gather the qualitative impact of the approaches on human perception. As such, we perform a user study following the previous approach by \citet{vandenhende2022making} to compare the proposed approach with the existing one. Particularly, we gather insights from experts in bird identification, as bird identification is closely related to the purpose of the classifier model. It might thus be worthwhile to base the counterfactuals on real-life explanations of bird identification.

\subsection{User Study Setup}\label{sec:userstudysetup}

\begin{figure}[tbp]
    \centering
    \includegraphics[width=1.0\linewidth]{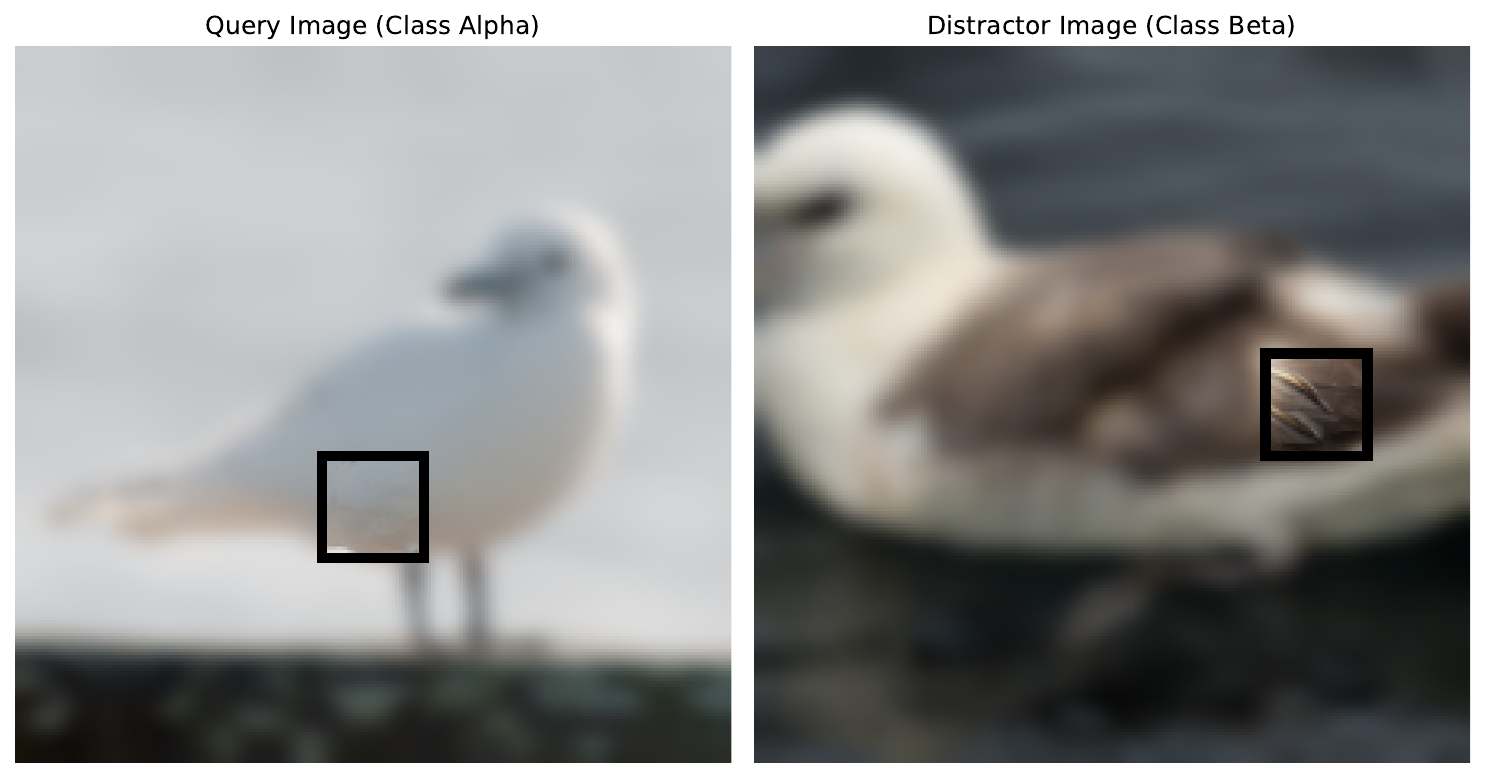}
    \caption{Example of a training image used in the user study, displaying the query class \enquote{Ivory Gull}, the distractor class \enquote{Northern Fulmar}, and the first edit locations for the proposed approach. Areas outside the edit locations are blurred.}
    \label{fig:study_train_example}
\end{figure}

We replicate the study setup from the user study performed by \citet{vandenhende2022making}, in which participants perform classification with the aid of the previously created explanations. Given a fixed query class (labeled \enquote{Alpha}) and distractor class (labeled \enquote{Beta}), participants are first shown ten testing images belonging to either class and asked to label them. As the participants have no information on the classes, they are expected to answer that they do not know. They are then shown ten counterfactual explanations (training images) of the first edit locations, presented as in \autoref{fig:study_train_example} with a blur applied to everything except the features to be edited. After this, participants are shown the ten testing images once more and are expected to classify them as class \enquote{Alpha} or \enquote{Beta}. While this was a binary choice in the existing work, we expand on this with a bipolar Likert item with answers of \enquote{Alpha (Certain)}, \enquote{Alpha (Uncertain)}, \enquote{Beta (Uncertain)} and \enquote{Beta (Certain)}. While both \enquote{Certain} and \enquote{Uncertain} answers are treated the same when determining the correctness of answers, the additional certainty information is used to gather the perceived difficulty of a testing image.

\begin{table*}[t]
    \centering
    \setlength{\tabcolsep}{6pt}
    \renewcommand{\arraystretch}{1.1}
    \caption{Classes on the CUB-200-2011 dataset and the distractor class for them with at least 20 images among them where the first edits between the proposed approach and the approach by \citet{vandenhende2022making} are distinct.}
    \begin{tabular}{lll} \toprule
         \textbf{Query Class} & \textbf{Distractor Class} & \textbf{\# Valid Images} \\ \midrule
         Downy Woodpecker & Whip-poor-will & 25 \\
         \rowcolor{lightgray} Ivory Gull & Northern Fulmar & 24 \\
         Nighthawk & Whip-poor-will & 24 \\
         \rowcolor{lightgray} LeConte's Sparrow & Nelson's Sharp-tailed Sparrow & 21 \\
         Cactus Wren & Chuck-will's-widow & 21 \\
         \rowcolor{lightgray} Purple Finch & Pine Grosbeak & 20 \\
         Blue Jay & Florida Jay & 20 \\ \bottomrule
    \end{tabular}
    \label{tab:distinctness}
\end{table*}

Because we want to compare the proposed approach with the existing one by \citet{vandenhende2022making}, we select classes that generate different explanations between both approaches. If the explanations used in the training images were identical between the approaches, we would gain little insight into the difference between the approaches. As such, we limit the selection of query images to only those whose first edits are different between the approaches. As there are $10$ training images and $10$ distractor images, a class needs to have $20$ images with different explanations on the first edit to be eligible. Among each image of the testing partition of the dataset, $71.3\%$ match the query cell on the first edit, $58.7\%$ match the distractor cell, and $46.8\%$ match both. Therefore, $53.2\%$ of images fulfill the quality of not having the same first edit between the existing and proposed approaches. When limiting the classes to only those that have at least $20$ different edits among their images, only the $7$ classes listed in \autoref{tab:distinctness} out of the $200$ classes in the dataset fulfill this condition. In order to generate a user study with these conditions, we create pairs of studies, with one being based on the existing approach and one based on the proposed one. Between these, the training and testing images are set to be as close to one another as possible, particularly for the query images, as showing different edits over the same query images can show the differences between the approaches.

As one of the goals is to gather insights from the participants, we add optional plain text queries: for each classification of the testing images, participants are asked to briefly explain their decision. Additionally, they are also given the option to describe their general approach in identifying the bird species. To evaluate these results, we use a keyword frequency approach. In order to determine familiarity with bird identification, we introduce a Likert item to let the users judge their familiarity on a scale of \enquote{1} (no familiarity) to \enquote{5} (very familiar), as well as three multiple-choice questions on identifying particular bird species. Each question has three different species as options, as well as \enquote{Don't Know}. The options increase in similarity for further questions by using more related species. These questions are meant to measure expertise and determine whether there exists a correlation between the familiarity and their performance in identifying bird species.

We use two pairs of studies, with each pair based on the existing and proposed approach, respectively: study 1 is based on the query-distractor-pair of \enquote{Ivory Gull} and \enquote{Northern Fulmar}, while study 2 is based on \enquote{LeConte's Sparrow} and \enquote{Nelson's Sharp-tailed Sparrow}. These studies are randomized by distributing a single URL that randomly redirects to one of the four individual studies. Outreach was performed via both e-mails and online forums: students of the Hasso Plattner Institute were notified via an e-mail about the study, as well as students of the biology, chemistry and nutritional sciences courses from the University of Potsdam. We also sent the survey to online forums frequently visited by bird identification experts in order to gather responses from various levels of knowledge and experience. For this study, we used /r/Ornithology\footnote{\href{https://www.reddit.com/r/Ornithology/}{https://www.reddit.com/r/Ornithology/}}, which is described as a forum \enquote{dedicated to the scientific study of wild birds}, /r/birding\footnote{\href{https://www.reddit.com/r/birding/}{https://www.reddit.com/r/birding/}}, which is a forum for bird enthusiasts, and /r/whatsthisbird\footnote{\href{https://www.reddit.com/r/whatsthisbird/}{https://www.reddit.com/r/whatsthisbird/}}, which is a forum specifically focused on bird identification and therefore uniquely suited to the expertise we are seeking in this study. Some participants were also sought out via personal contact.

\subsection{User Study Results}\label{sec:userstudyresults}

\begin{figure}[tbp]
    \begin{captionbeside}{Bar plot of the responses sorted by selected familiarity with birds, split by the source of their referral.}[r]
        \raisebox{\dimexpr\fontcharht\font`X-\height\relax}{\includegraphics[width=0.5\linewidth]{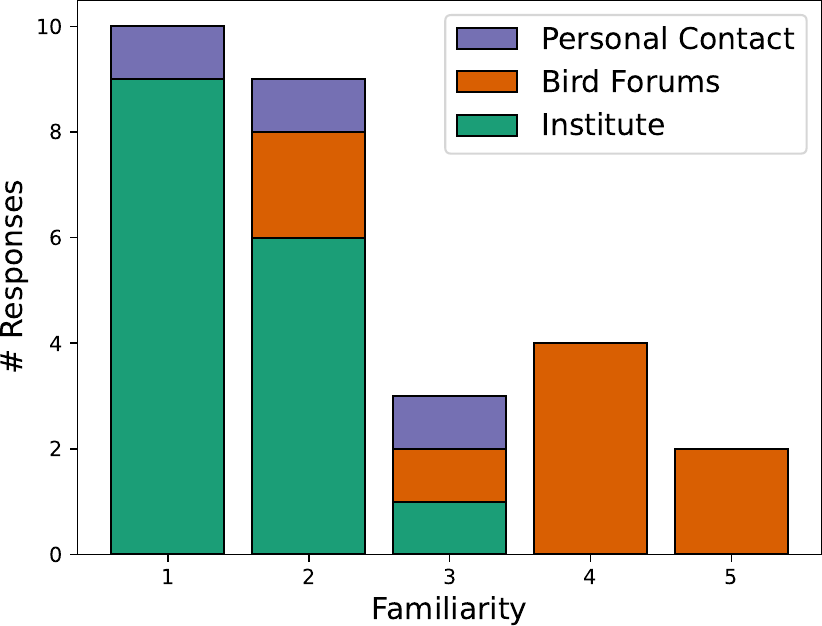}}
    \end{captionbeside}
    \label{fig:familiarity_count}
\end{figure}

Our user study received $28$ total responses, divided as follows: study 1 received $7$ responses for the existing approach and $9$ for the proposed approach, and study 2 received $6$ responses for the existing approach and $6$ responses for the proposed approach. Split by mode of referral, $16$ respondents were gathered via the Hasso Plattner Institute e-mail, $9$ via the bird forums, and $3$ were personally contacted. The outreach to the University of Potsdam yielded no responses. The distribution of familiarity based on the referral source can be seen in \autoref{fig:familiarity_count}, which shows that the people with the highest subjective familiarity are from the group of bird enthusiast forums, with that source making up the entirety of familiarity \enquote{4} and \enquote{5}. Notably this distribution does not appear to be Gaussian, as one might expect for a distribution across a wider population. Instead, our data indicates two peaks at both very low and high familiarity. It is possible that a familiarity of \enquote{3} might be hard to realistically quantify for participants. They might be more likely to see themselves as a novice or an expert instead. Additionally, our study combines answers from people selected from what can be assumed to be the general populace w.r.t. bird familiarity, as well as from experts. Each of these two groups appears to be distributed around one end of the scale of familiarity.

\begin{figure}[tbp]
    \begin{captionbeside}{Bar plot of the responses sorted by selected familiarity with birds. Bars are split by correctness of the answers.}[r]
        \raisebox{\dimexpr\fontcharht\font`X-\height\relax}{\includegraphics[width=0.5\linewidth]{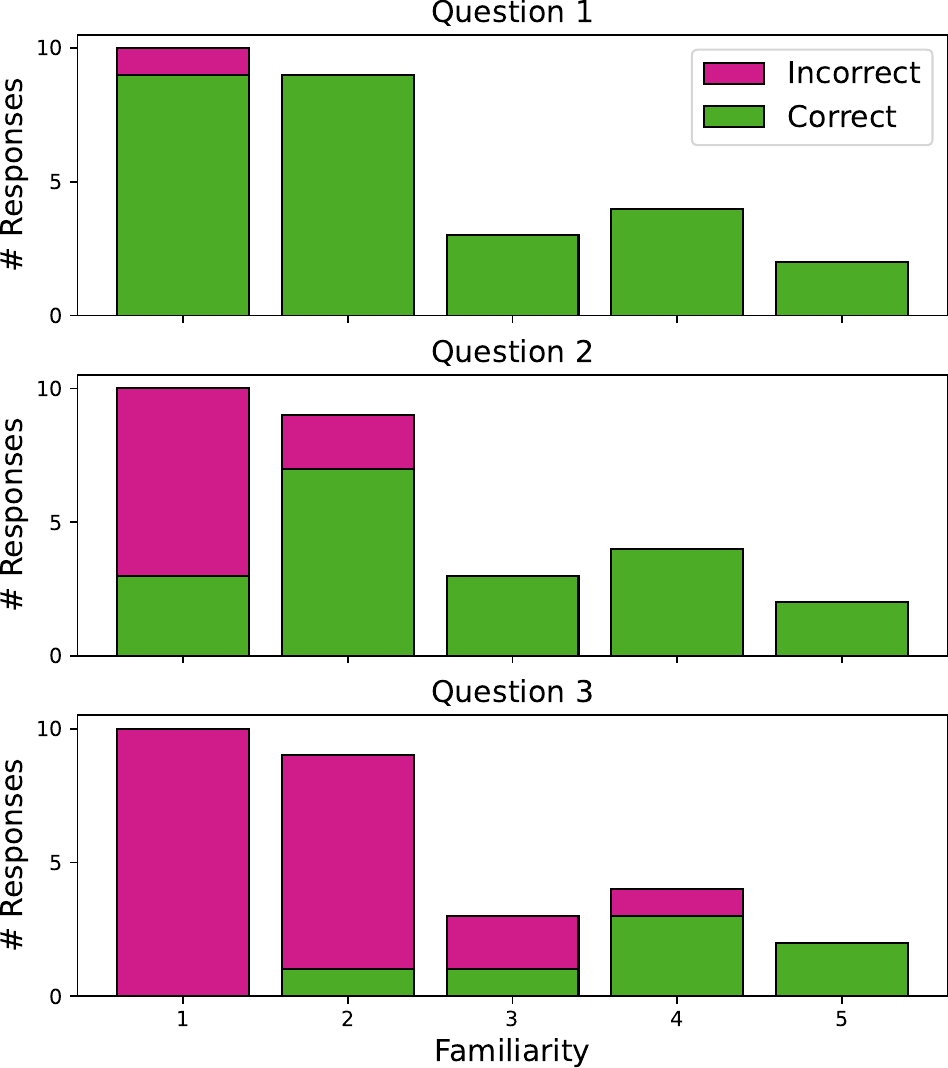}}
    \end{captionbeside}
    \label{fig:familiarity_correlation_bar}
\end{figure}

In order to more clearly quantify the subjective familiarity evaluation of the participants, we also compare and correlate that data with the performance on the three introductory questions on bird identification. The results of that can be seen in \autoref{fig:familiarity_correlation_bar}, where higher levels of familiarity consistently perform better than lower ones. Additionally, increasing questions are also answered correctly less often. We also correlate the subjective familiarity with the fraction of introductory questions answered correctly: this yields a Spearman correlation of $0.77$ with a $p$-value of $<0.1\%$, indicating a high correlation between familiarity and performance on the introductory questions. Through the combination of the subjective perception and identification questions, it appears that participants overall were accurate in their perception of familiarity.

\begin{figure}[tbp]
    \centering
    \begin{subfigure}{0.45\linewidth}
        \centering
        \includegraphics[width=\linewidth]{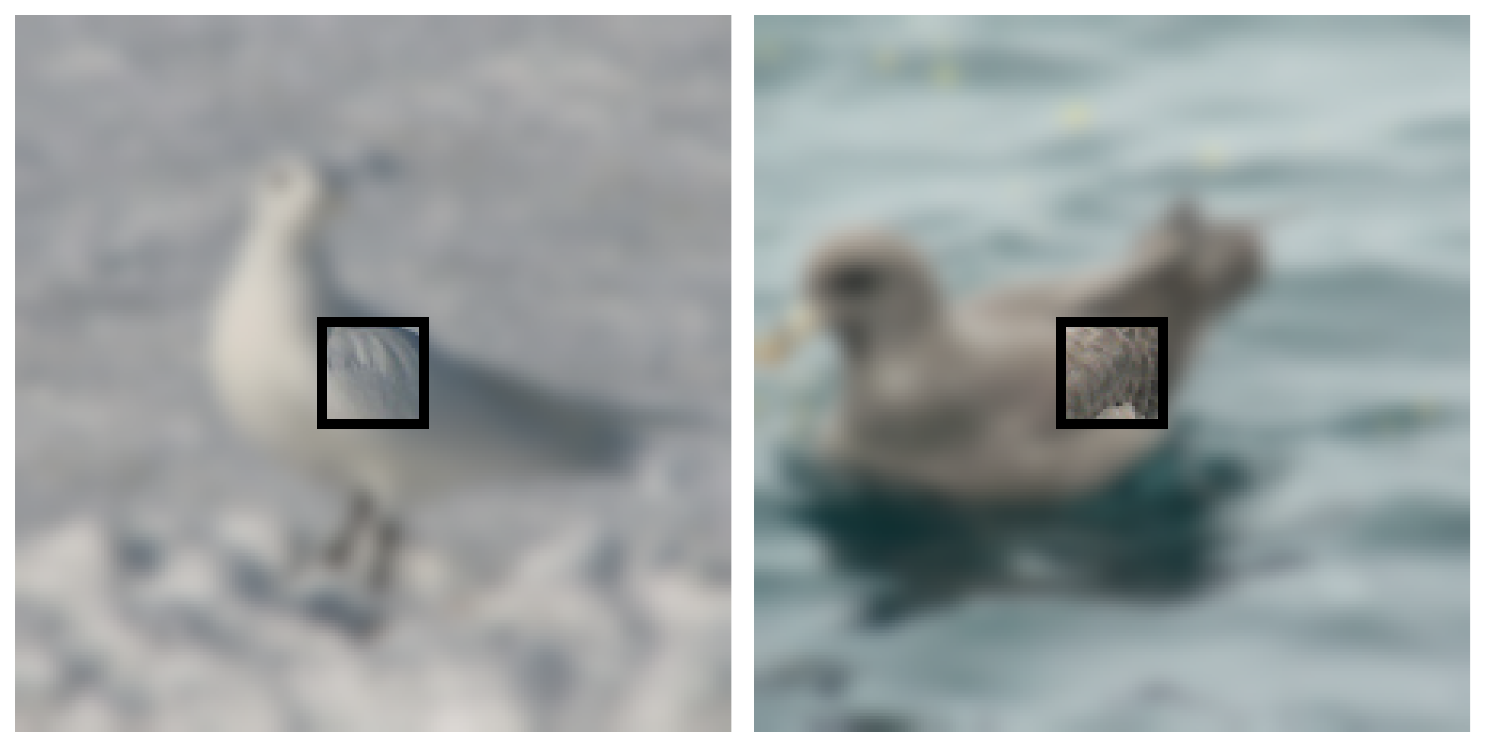}
        \caption{Study 1, \citet{vandenhende2022making}}
        \label{fig:study_train1v}
    \end{subfigure}
    \hfill
    \begin{subfigure}{0.45\linewidth}
        \centering
        \includegraphics[width=\linewidth]{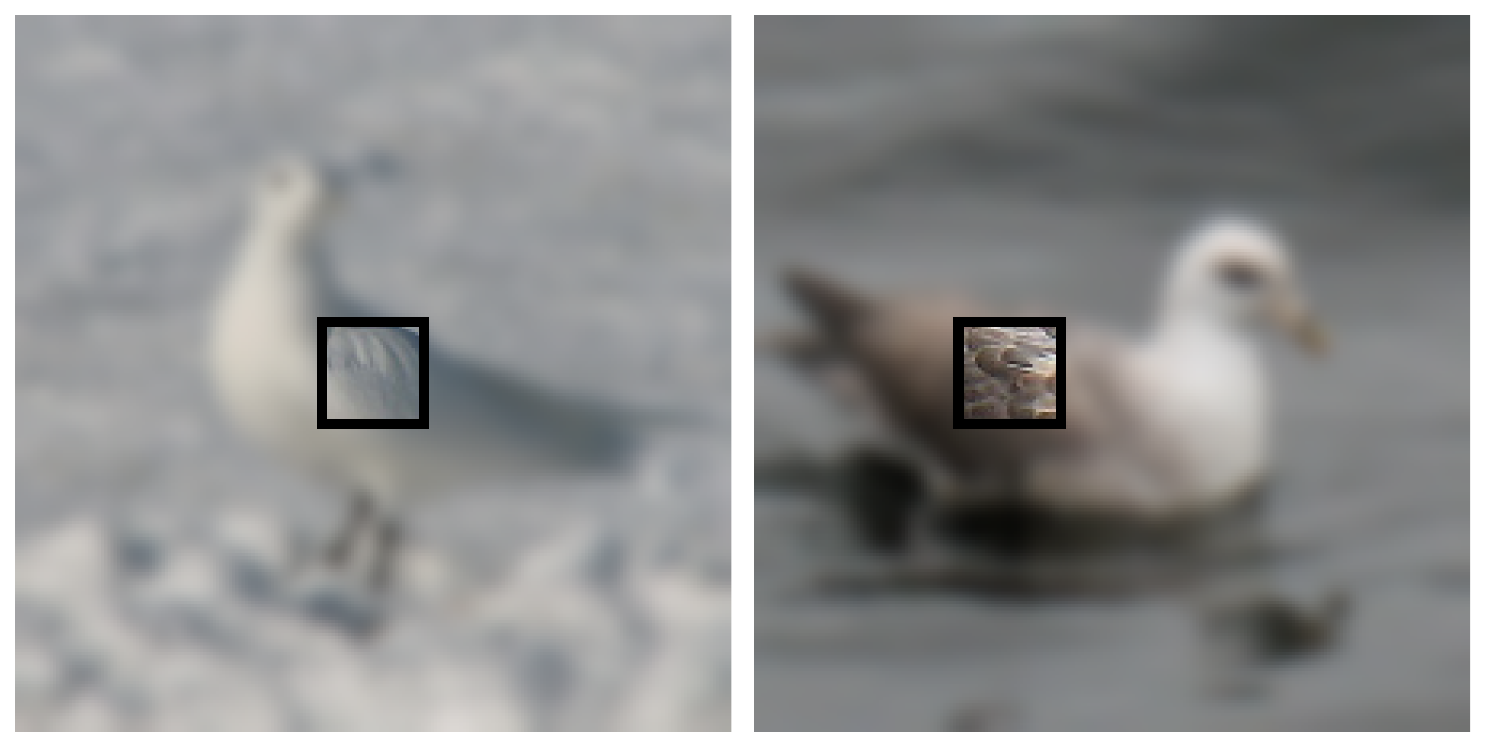}
        \caption{Study 1, \citet{boettger2023visual}}
        \label{fig:study_train1p}
    \end{subfigure}
    \par\medskip
    \begin{subfigure}{0.45\linewidth}
        \centering
        \includegraphics[width=\linewidth]{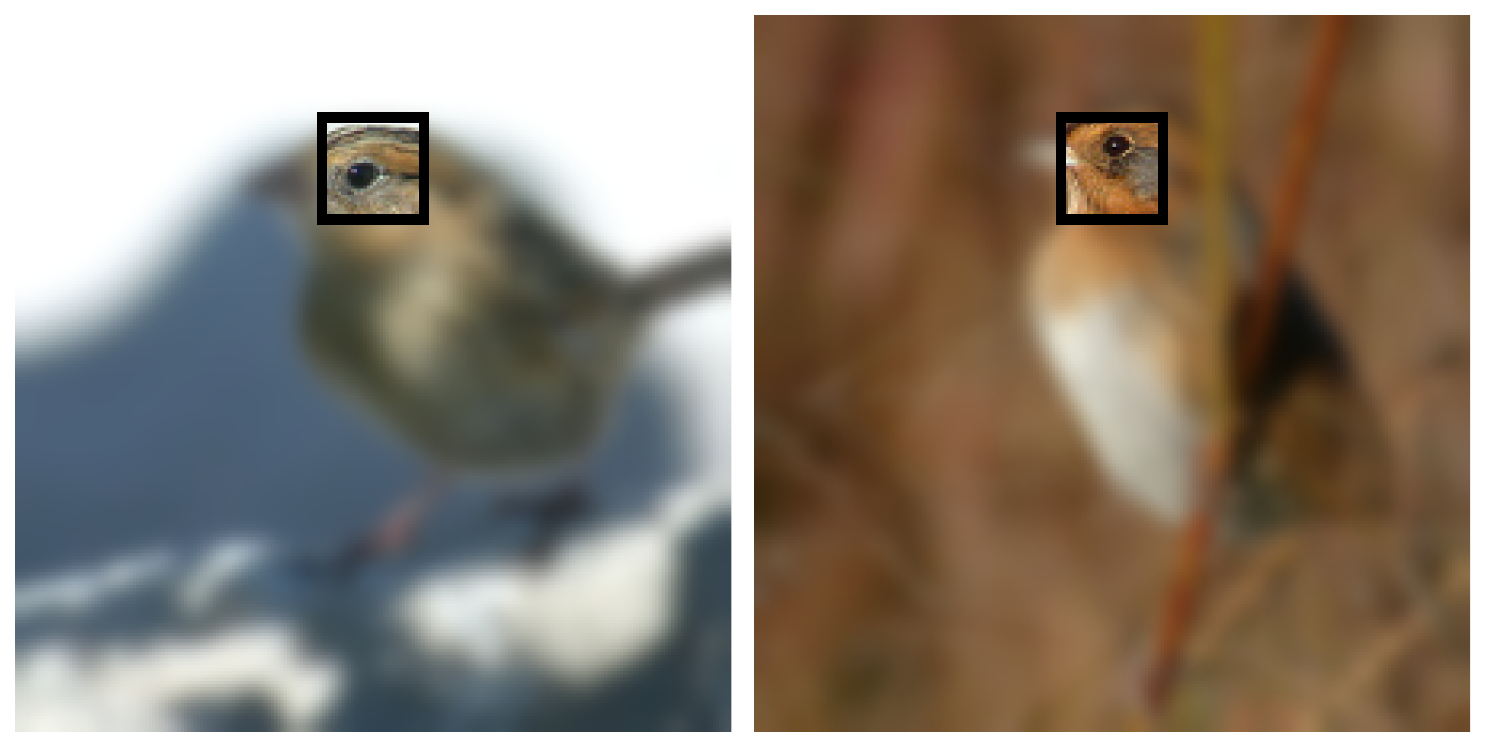}
        \caption{Study 2, \citet{vandenhende2022making}}
        \label{fig:study_train2v}
    \end{subfigure}
    \hfill
    \begin{subfigure}{0.45\linewidth}
        \centering
        \includegraphics[width=\linewidth]{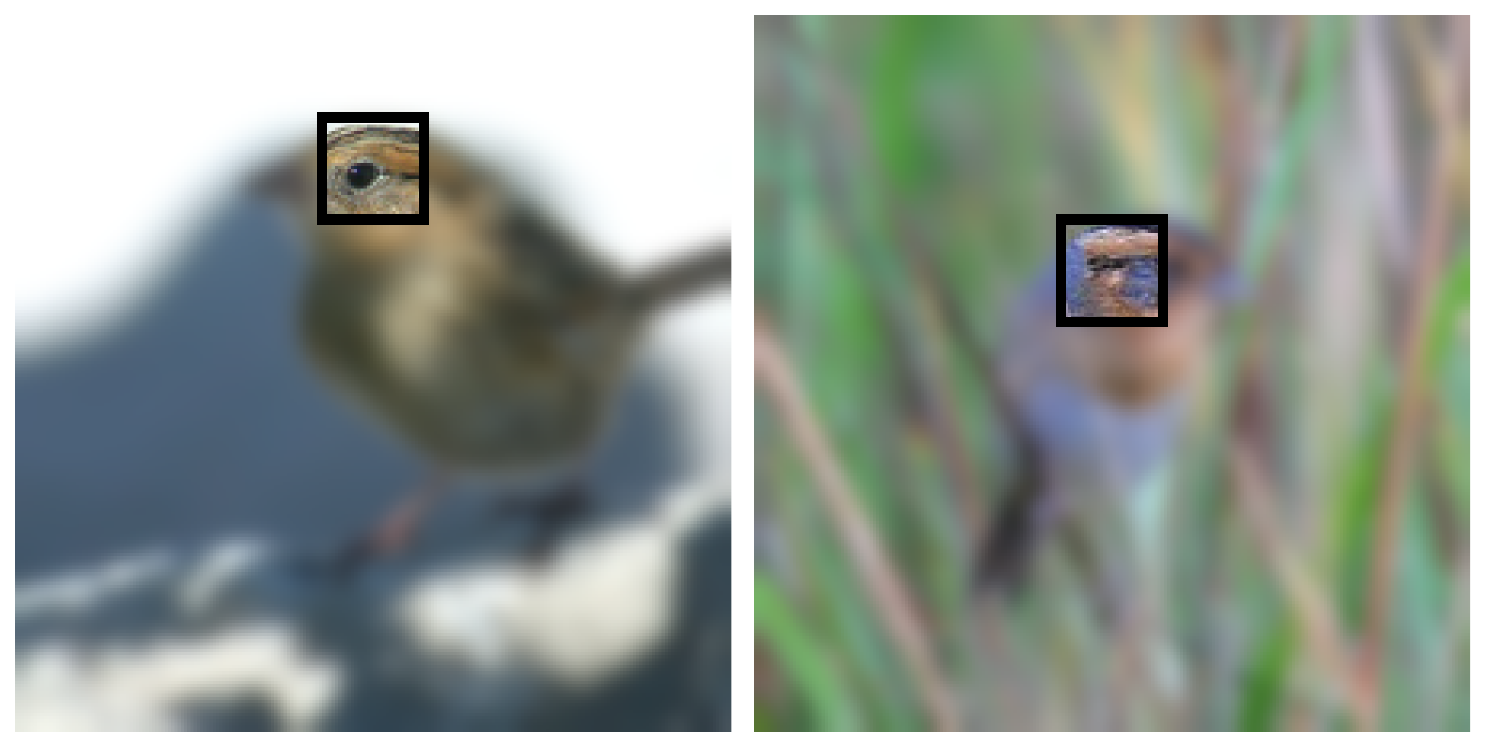}
        \caption{Study 2, \citet{boettger2023visual}}
        \label{fig:study_train2p}
    \end{subfigure}
    \caption{Comparison of pairs of training images from the studies based on the proposed approach and the one by \citet{vandenhende2022making}, showing images of an \enquote{Ivory Gull} (left) and \enquote{Northern Fulmar} (right) for study 1 and a \enquote{LeConte's Sparrow} (left) and \enquote{Nelson's Sharp-tailed Sparrow} (right) for study 2.}
    \label{fig:study_train}
\end{figure}

\begin{figure}[tbp]
    \centering
    \begin{subfigure}{0.45\linewidth}
        \centering
        \includegraphics[width=\linewidth]{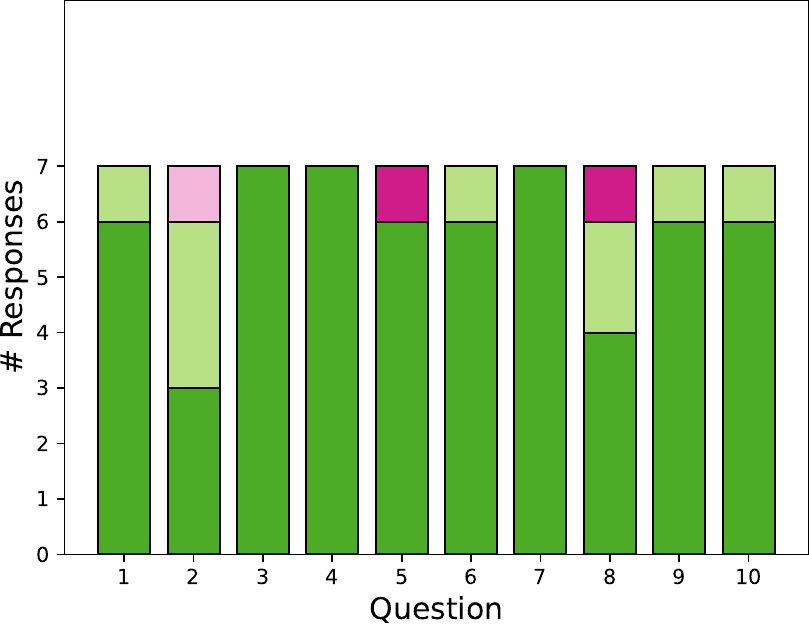}
        \caption{Study 1, \citet{vandenhende2022making}}
        \label{fig:accuracy1v}
    \end{subfigure}
    \hfill
    \begin{subfigure}{0.45\linewidth}
        \centering
        \includegraphics[width=\linewidth]{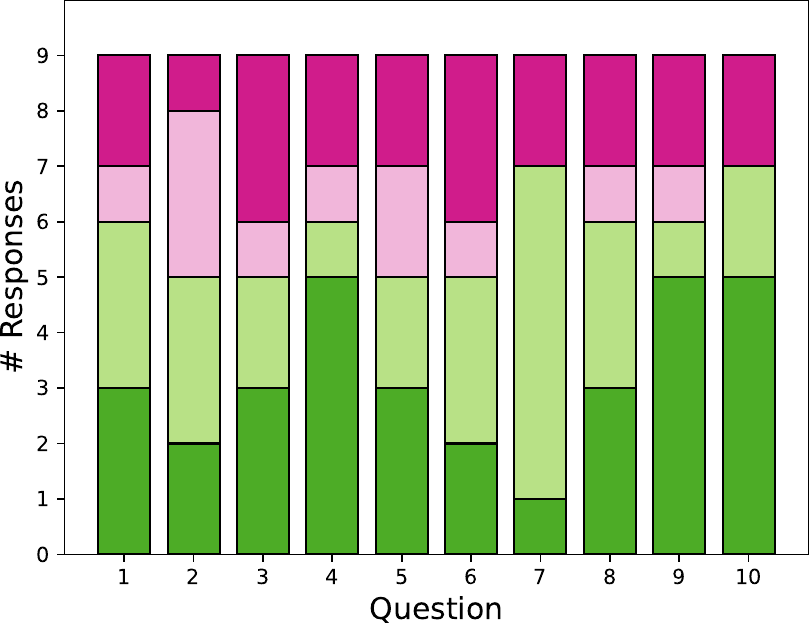}
        \caption{Study 1, \citet{boettger2023visual}}
        \label{fig:accuracy1p}
    \end{subfigure}
    \\
    \medskip
    \begin{subfigure}{0.45\linewidth}
        \centering
        \includegraphics[width=\linewidth]{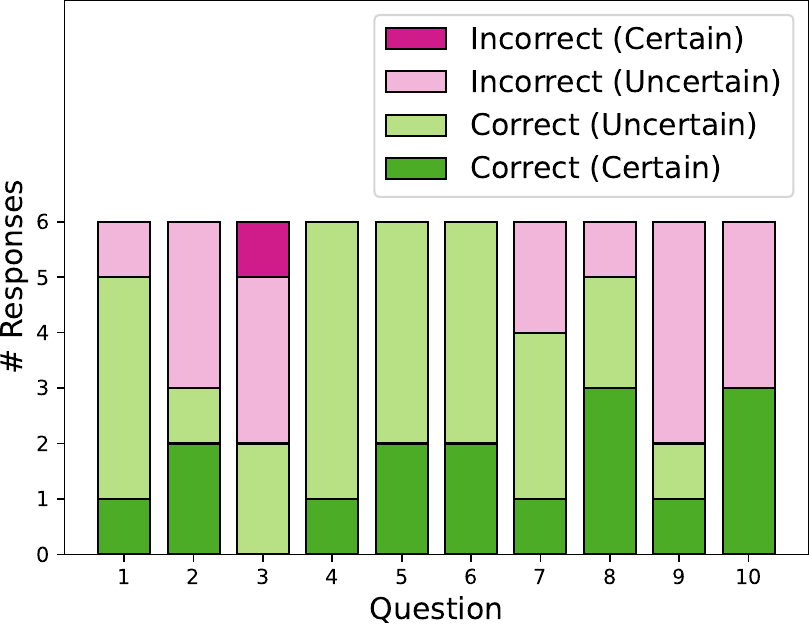}
        \caption{Study 2, \citet{vandenhende2022making}}
        \label{fig:accuracy2v}
    \end{subfigure}
    \hfill
    \begin{subfigure}{0.45\linewidth}
        \centering
        \includegraphics[width=\linewidth]{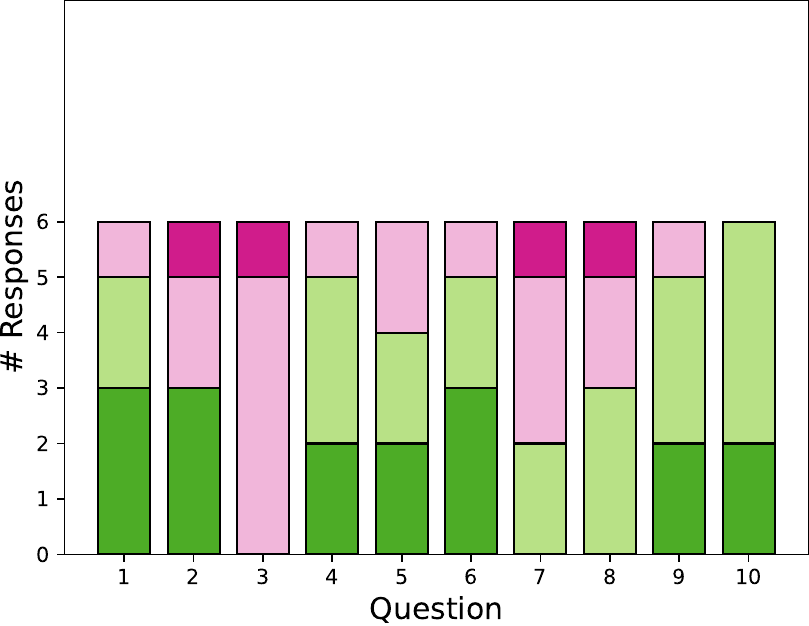}
        \caption{Study 2, \citet{boettger2023visual}}
        \label{fig:accuracy2p}
    \end{subfigure}
    \caption{Bar plots of the distribution of each of the answers for each question. Bars are split by correctness of the answers.}
    \label{fig:accuracy}
\end{figure}

\begin{table*}[t]
    \centering
    \caption{Frequency list of common words among user-given explanations for each study and the final mental model. Two-letter words, filler words such as \enquote{the} and \enquote{and}, as well as non-specific words such as \enquote{bird}, \enquote{alpha}, and \enquote{beta} are not counted, and British and American English spellings are unified. Additionally, words being included in another word are counted as that word, meaning that, i.e., \enquote{colors} and \enquote{coloration} are both counted under \enquote{color}.}
    \footnotesize
    \setlength{\tabcolsep}{4pt}
    \begin{tabular}{*{4}{c}c*{4}{c}} \toprule
         \multicolumn{4}{c}{\textbf{Study 1}} && \multicolumn{4}{c}{\textbf{Study 2}} \\ \cmidrule{1-4} \cmidrule{6-9}
         \multicolumn{2}{c}{\citet{vandenhende2022making}} & \multicolumn{2}{c}{\citet{boettger2023visual}} && \multicolumn{2}{c}{\citet{vandenhende2022making}} & \multicolumn{2}{c}{\citet{boettger2023visual}} \\[0.2ex]
         Word & \# & Word & \# && Word & \# & Word & \# \\ \cmidrule(r){1-2} \cmidrule(l){3-4} \cmidrule(r){6-7} \cmidrule(l){8-9}
         wing & 5 & color & 6 && eye & 4 & feather & 5 \\
         \rowcolor{lightgray} white & 4 & wing & 6 && color & 4 & eye & 5 \\
         gray & 4 & white & 6 && area & 3 & beak & 3 \\
         \rowcolor{lightgray} color & 3 & feather & 4 && head & 3 & stripes & 3 \\
         bill & 3 & dark & 2 && stripe & 3 & dark & 2 \\
         \rowcolor{lightgray} brow & 2 & brown & 2 && dark & 2 & color & 2 \\
         feathers & 2 & gray & 2 && beak & 2 & light & 2 \\
         \rowcolor{lightgray} tubenose & 2 & bill & 2 && gray & 2 & pattern & 2 \\
         fulmar & 2 &&&& black & 2 && \\
         \rowcolor{lightgray} ivory & 2 &&&& white & 2 && \\
         gull & 2 &&&&&&& \\
         \rowcolor{lightgray} eye & 2 &&&&&&& \\
         spots & 2 &&&&&&& \\
         \rowcolor{lightgray} leg & 2 &&&&&&& \\
         dark & 2 &&&&&&& \\ \bottomrule
    \end{tabular}
    \label{tab:word_frequency}
\end{table*}

Within study 1, participants are asked to distinguish between the species \enquote{Ivory Gull} and \enquote{Northern Fulmar}. An example of training images shown to participants can be seen in \autoref{fig:study_train1v} for the existing approach and \autoref{fig:study_train1p} for the proposed one. The existing approach yields an accuracy of $95.71\%$ of determining the class, while the proposed approach yields $64.44\%$. Additionally, for the existing approach, there also is a high level of certainty: $85.71\%$ of responses were \enquote{Certain}, compared to $58.89\%$ of responses on the existing approach. The high level of accuracy when using the existing approach can also be seen in \autoref{fig:accuracy1v}, especially when compared to the proposed approach in \autoref{fig:accuracy1p}. While the study using the existing approach has a higher average familiarity of $2.71$ than the one using the existing approach of $2.44$, the difference between them is small. The high accuracy and certainty, especially when using the existing approach by \citet{vandenhende2022making}, might be explained by the relative distinctness of the two bird species, particularly in the wing color. This is supported by a word frequency analysis of the participants' explanations in \autoref{tab:word_frequency}: in both approaches, \enquote{color} and \enquote{wing} are used very frequently, as well as color words such as \enquote{white}, \enquote{gray}, or \enquote{dark}.

For study 2 on the species \enquote{LeConte's Sparrow} and \enquote{Nelson's Sharp-tailed Sparrow}, we observe an overall lower accuracy compared to study 1. For these studies, examples of training images are \autoref{fig:study_train2v} and \autoref{fig:study_train2p}. The existing approach yields an average accuracy of $70.00\%$, while the proposed approach yields one of $63.33\%$, which is a smaller decrease than in the existing approach. Additionally, the same decrease is seen in the average certainty, which has gone down to $35.00\%$ for the existing approach and $28.33\%$ for the proposed one. This lower accuracy and certainty is also visible in the plots in \autoref{fig:accuracy2v} and \autoref{fig:accuracy2p}. The decrease in accuracy and certainty implies that study 2 presents a more difficult classification task than study 1, which is supported by the keyword analysis: as opposed to larger areas like \enquote{wings}, the focus here is on the color of the \enquote{eye} and the \enquote{area} surrounding it, as well as the \enquote{beak}. The relevant colors here are \enquote{dark} and \enquote{light}, which are not as clear as the dark and white colors that distinguished the species in study 1. Additionally, the words \enquote{stripe} and \enquote{pattern} were used, which are less immediately obvious than flat colors, especially at the $224 \times 224$ resolution with potential blur.

Using the familiarity with birds for each participant, we are able to determine the Spearman correlation between the familiarity and the accuracy of their responses. The results of that, shown in \autoref{tab:familiarity_accuracy_correlation}, indicate little correlation between familiarity and accuracy. For study 2 using the existing approach, the absolute correlation is highest at $0.58$, but the $p$-value of $22.4\%$ still falls over the usual threshold of $\alpha = 5\%$, indicating that the null hypothesis of the values being unrelated cannot be ruled out. When considering each of the studies together, the $p$-value of $26.1\%$ is also too high to indicate correlation.

\begin{table*}[t]
    \centering
    \caption{Spearman correlation $r$ and related $p$-values for the correlation between the familiarity and relative accuracy at that familiarity for each response in each study configuration as well as over all studies cumulatively. The left scale is used for correlation, the right for $p$-values.}
    \setlength{\tabcolsep}{6pt}%
    \renewcommand{\arraystretch}{1.6}%

    \begin{tabular}{rrrcc}
        \multicolumn{1}{c}{\strut} & \multicolumn{1}{c}{$r$} & \multicolumn{1}{c}{$p(r)$} & \multicolumn{1}{c}{} & \multicolumn{1}{c}{} \\
        Study 1, \citet{vandenhende2022making} & \heatcell{0.99648,0.89084,0.58351}{$0.30$} & \heatcell{0.43016,0.67108,0.81676}{\strut$51.8$\%} & \multirow{5}{*}{\includegraphics{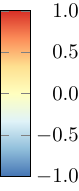}} & \multirow{5}{*}{\includegraphics{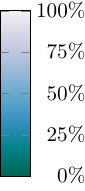}} \\
        Study 1, \citet{boettger2023visual} & \heatcell{0.93419,0.97452,0.87003}{$-0.18$} & \heatcell{0.60944,0.72798,0.8509}{\strut$63.9$\%} &  &  \\
        Study 2, \citet{vandenhende2022making} & \heatcell{0.9903,0.6384,0.40565}{$0.58$} & \heatcell{0.07782,0.52606,0.61386}{\strut$22.4$\%} &  &  \\
        Study 2, \citet{boettger2023visual} & \heatcell{0.90503,0.96323,0.92363}{$-0.26$} & \heatcell{0.57535,0.71716,0.8444}{\strut$61.6$\%} &  &  \\
        Overall & \heatcell{0.9974,0.92,0.62773}{$0.22$} & \heatcell{0.12308,0.53911,0.66084}{\strut$26.1$\%} &  &  \\
    \end{tabular}
    \label{tab:familiarity_accuracy_correlation}
\end{table*}

\section{Discussion}\label{sec:discussion}

We observe that throughout the computational experiments, the proposed approach outperforms the existing one by \citet{vandenhende2022making}, particularly in the KP metrics, where we can observe an improvement of at least \numprint[\text{pp}]{7.3} and up to \numprint[\text{pp}]{24.6}. However, the results of the user study indicate worse performance when using the proposed approach, with a decrease in accuracy of at least \numprint[\text{pp}]{6.67} and up to \numprint[\text{pp}]{31.27}. The proposed loss term $\mathcal{L}_p$ is further explainable in its function and computation. This is in contrast with the semantic consistency loss $\mathcal{L}_s$, which uses an auxiliary model, and thus understanding $\mathcal{L}_s$ would require understanding the auxiliary model. \citet[p.~210]{rudin2019stop} proposed that \enquote{no black box should be deployed when there exists an interpretable model with the same level of performance} when considering the goal of explainability. As the proposed approach performs better than the existing one in the computational experiments while also being more explainable, it fulfills that goal.

\paragraph{Statistical Analysis.}

The addition of the semantic parts loss $\mathcal{L}_p$ in the proposed approach is the main reason for the improvements in the KP metrics, as the definition of $\mathcal{L}_p$ in \hyperref[eq:partsloss]{Equation~T1.C} is based on editing between the same semantic part, which same-KP is based on too, see \autoref{eq:samekp}. To examine this increase in more detail, we consider the ratio $\frac{KP_S}{KP_N}$, which calculates the fraction among all those edits that were near a semantic part (i.e., are considered near-KP) that also edit the same semantic part (i.e., are considered same-KP). When considering the ratio over only the first edit of each query image, $\frac{KP_S}{KP_N}$ is $52.5\%$ using the existing approach and $68.8\%$ using the proposed approach. The ratio over all edits shows an even greater increase, going from $50.8\%$ on the existing approach to $73.0\%$ on the proposed one. This indicates that the improvement in KP metrics is caused not just by encouraging more edits that are on semantic parts in general. Instead, it increases same-KP metrics even among those edits that are already considered near-KP.

However, despite this increase in metric performance, we observe a decrease in accuracy in the user study using the proposed approach. This indicates that the setup of the computational experiments does not properly model human perception. While we use the same set of metrics as the previous works by \citet{goyal2019counterfactual} and \citet{vandenhende2022making}, the proposed approach exploits these metrics, with some KP metrics reaching values of $100.0\%$ as seen in \autoref{tab:compare}. It is possible that optimizing the metrics to this extent loses the connection to human perception due to overfitting. Even with metrics that have been established in the previous work, there is no single best metric to use \citep{vilone2021notions}, and e.g., \citet{rosenfeld2021metrics} has proposed a novel set of metrics for user studies that lead to simpler and more coherent explanations. The way the KP metrics in particular are evaluated currently requires the use of the feature grid to quantize semantic part locations into a single feature cell. However, the corresponding body parts often extend over multiple feature cells. Additionally, the particular feature grid size of $7 \times 7$ is an arbitrarily chosen parameter, which is difficult to optimize as even small changes in feature grid size can greatly affect the specific positions of semantic parts. While we use the $7 \times 7$ size for consistency with the previous work, the previous work did not explain that choice of extent. We introduce the hyperparameter $t$ for the distance tolerance to lessen the reliance on the feature grid, but the KP metrics' reliance on the feature grid likely lead to it negatively influencing the KP metrics, as a higher value of $t$ can encourage edits that are not considered to be near-KP or same-KP. Due to this, the value for $t$ is chosen to be $t = 0.09$ through optimization, which is a low value given the full $7 \times 7$ extent of the feature grid.

\begin{figure}[tbp]
    \begin{captionbeside}{Bar plot of the distribution of responses in user study 1 with the proposed approach, with the responses of two outliers removed. Bars are separated by correctness of the answers.}[r]
        \raisebox{\dimexpr\fontcharht\font`X-\height\relax}{\includegraphics[width=0.5\textwidth]{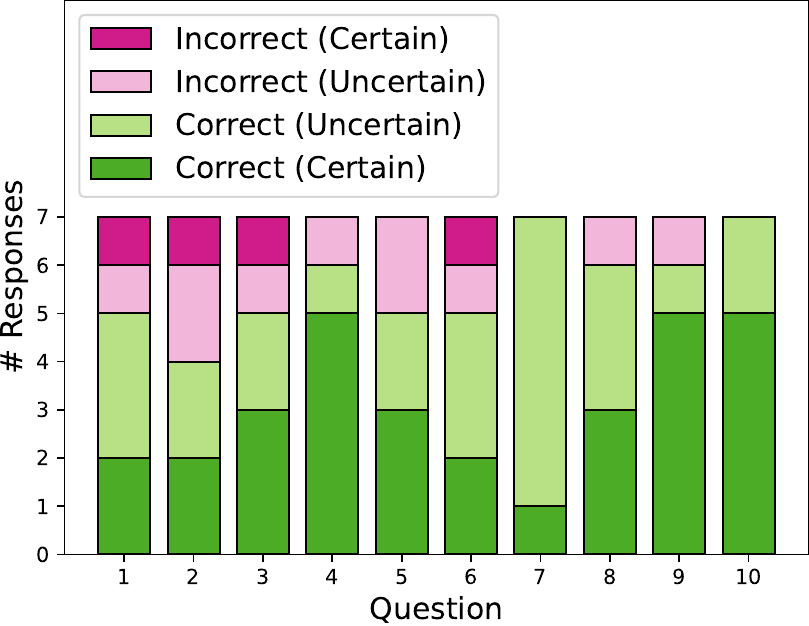}}
    \end{captionbeside}
    \label{fig:no_outliers}
\end{figure}

\paragraph{Qualitative Error Analysis.}

While the proposed approach in user study 1 yields a decrease in average accuracy of over \numprint[\text{pp}]{31.27}, it appears that $2$ out of the $9$ participants can be considered outliers, as their responses contain notable inconsistencies. Because the participants had the option to explain their decisions, this data allows us to analyze inconsistencies. In particular, both participants first explained class \enquote{Beta} with \enquote{dark wings} or a \enquote{dark mantle}, but for later responses used these explanations for answers of class \enquote{Alpha}. Given this apparent contradiction in reasoning, as well as the overall very low accuracy of only $10\%$, or 1 answer out of 10, it is likely that these participants mixed up the classes while answering the study. Removing these two outliers, as seen in \autoref{fig:no_outliers}, increases the average accuracy from $64.44\%$ to $80.00\%$, an increase of over \numprint[\text{pp}]{15.56}. However, the accuracy is still lower than that of the existing approach, which is $95.71\%$.

\begin{figure}[tbp]
    \centering
    \begin{subfigure}{0.45\linewidth}
        \centering
        \includegraphics[width=1.0\linewidth]{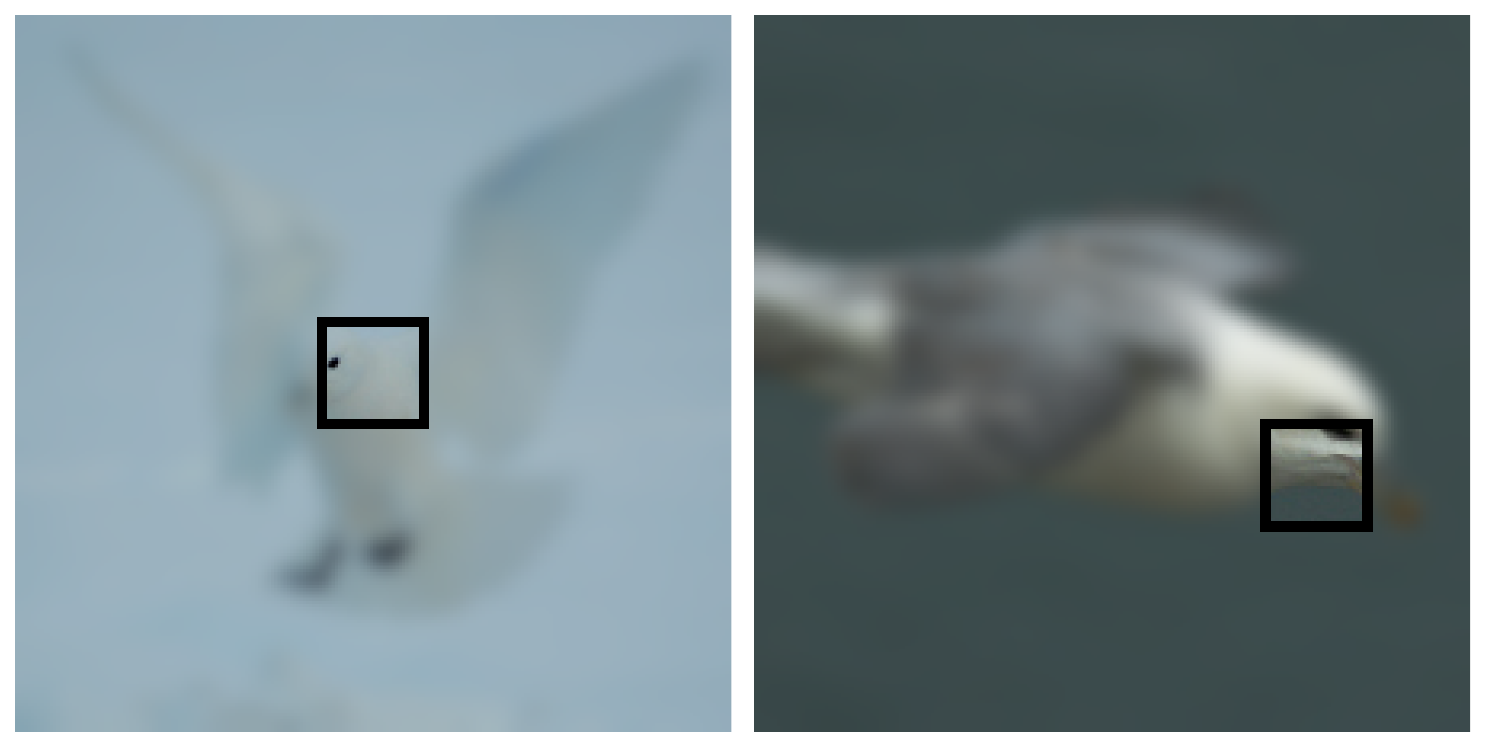}
        \caption{\citet{vandenhende2022making}}
        \label{fig:gull_beak_existing}
    \end{subfigure}
    \hfill
    \begin{subfigure}{0.45\linewidth}
        \centering
        \includegraphics[width=1.0\linewidth]{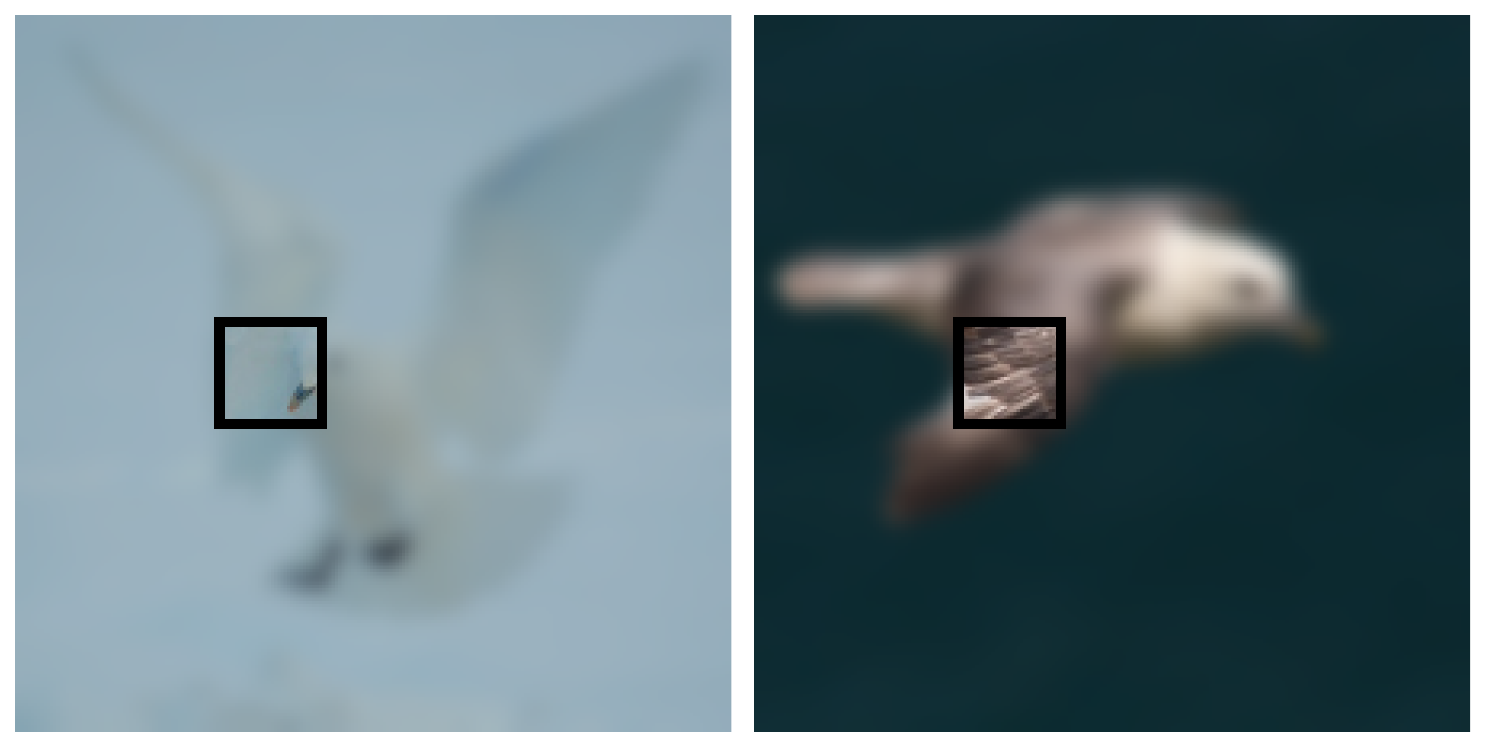}
        \caption{\citet{boettger2023visual}}
        \label{fig:gull_beak_proposed}
    \end{subfigure}
    \caption{Comparison of training image 2 for study 1 between the existing approach \citep{vandenhende2022making} and the proposed approach \citep{boettger2023visual}.}
    \label{fig:gull_beak}
\end{figure}

Other cases of mistakes in identification are likely caused by misleading explanations in the training images: training image 2 in user study 1 includes a query image with a pose that appears infrequently in the dataset. While the edit in the existing approach connects the query image's head to a head in the distractor image, as seen in \autoref{fig:gull_beak_existing}, the proposed approach instead connects the beak area to a wing in the distractor image, as seen in \autoref{fig:gull_beak_proposed}. Most participants on the proposed approach appear to have recognized this as incoherent and therefore ignored it, which is similar to previous findings that human participants can determine the areas in which an AI model is proficient and the ones in which it is not \citep{zhang2022you}. However, some participants used the beak color to distinguish the classes, potentially due to this training image. This might have led them to make incorrect decisions with an accompanying explanation containing \enquote{bicolored bill} or \enquote{single color bill}, even though both species of birds can display bills of either type. This might be supported by the fact that no training images for class \enquote{Beta} had focus on the bill, meaning that it was blurred for each of them and the pattern was therefore more difficult to recognize.

\begin{figure}[tbp]
    \centering
    \begin{subfigure}[t]{0.5\textwidth}
        \centering
        \includegraphics[width=1.0\linewidth]{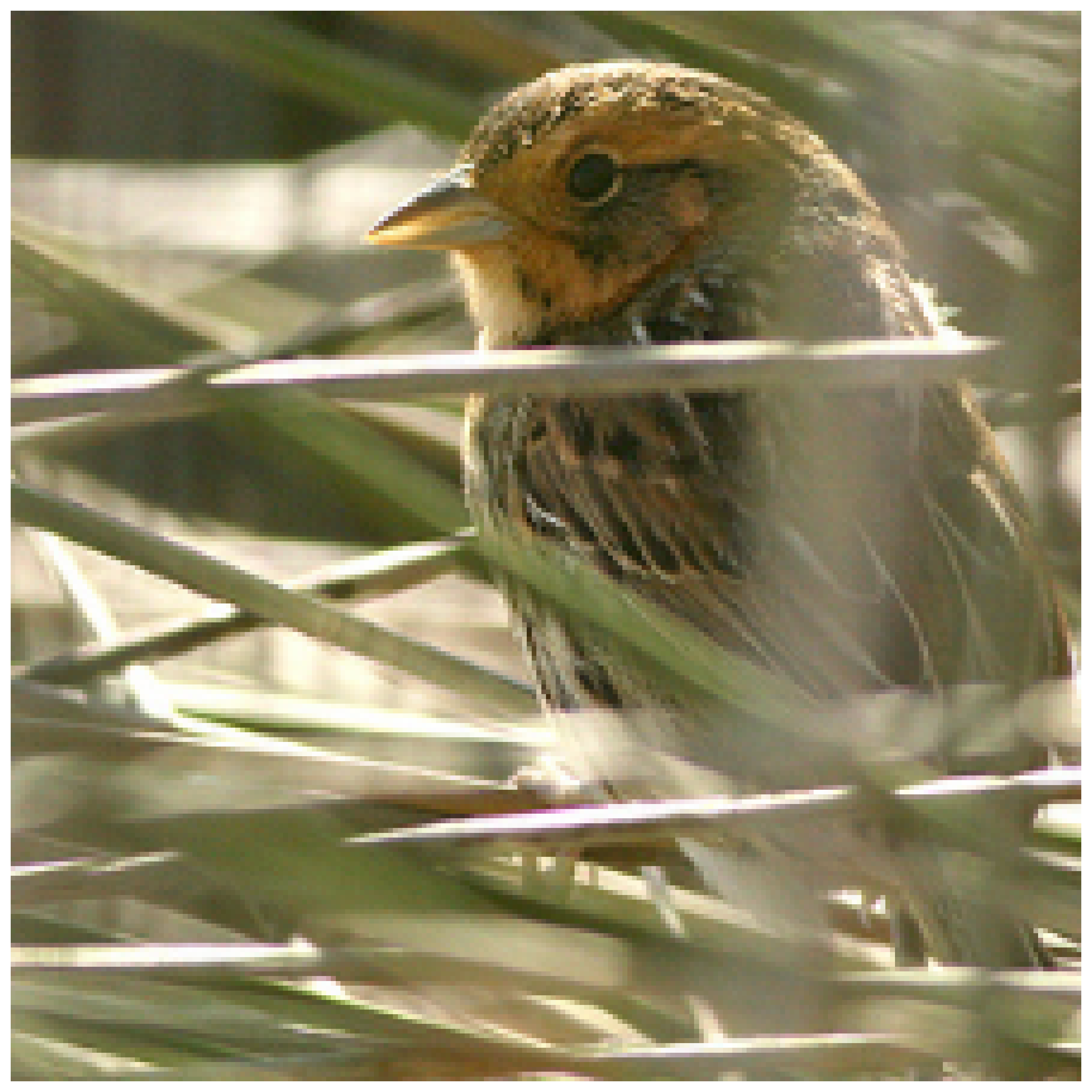}
        \caption{Testing image 3 (class \enquote{Beta}).}
        \label{fig:test_sparrow}
    \end{subfigure}
    \par\medskip
    \begin{subfigure}[t]{0.45\textwidth}
        \centering
        \includegraphics[width=1.0\linewidth]{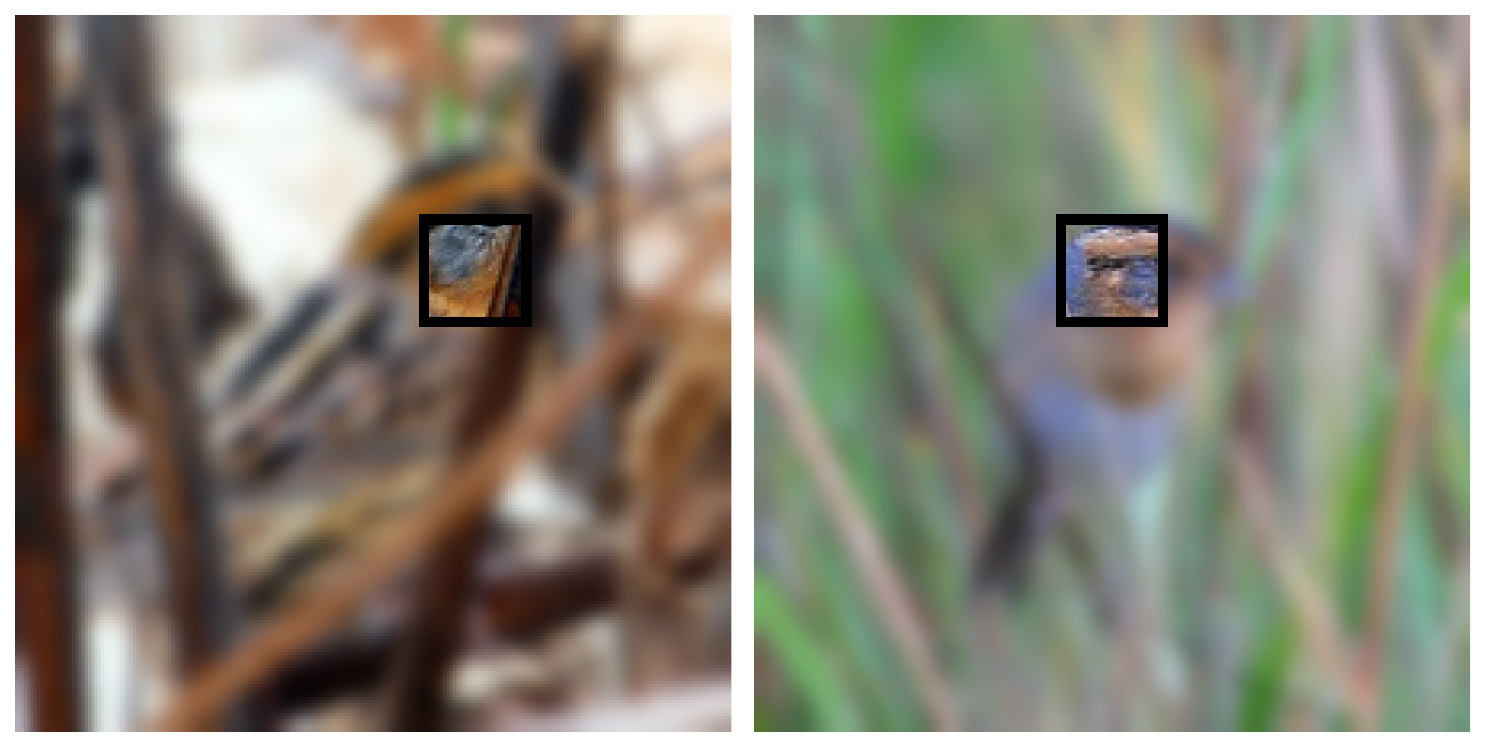}
        \caption{Training image 7; \citet{vandenhende2022making}.}
        \label{fig:train_sparrow_7_existing}
    \end{subfigure}
    \hspace{2em}
    \begin{subfigure}[t]{0.45\textwidth}
        \centering
        \includegraphics[width=1.0\linewidth]{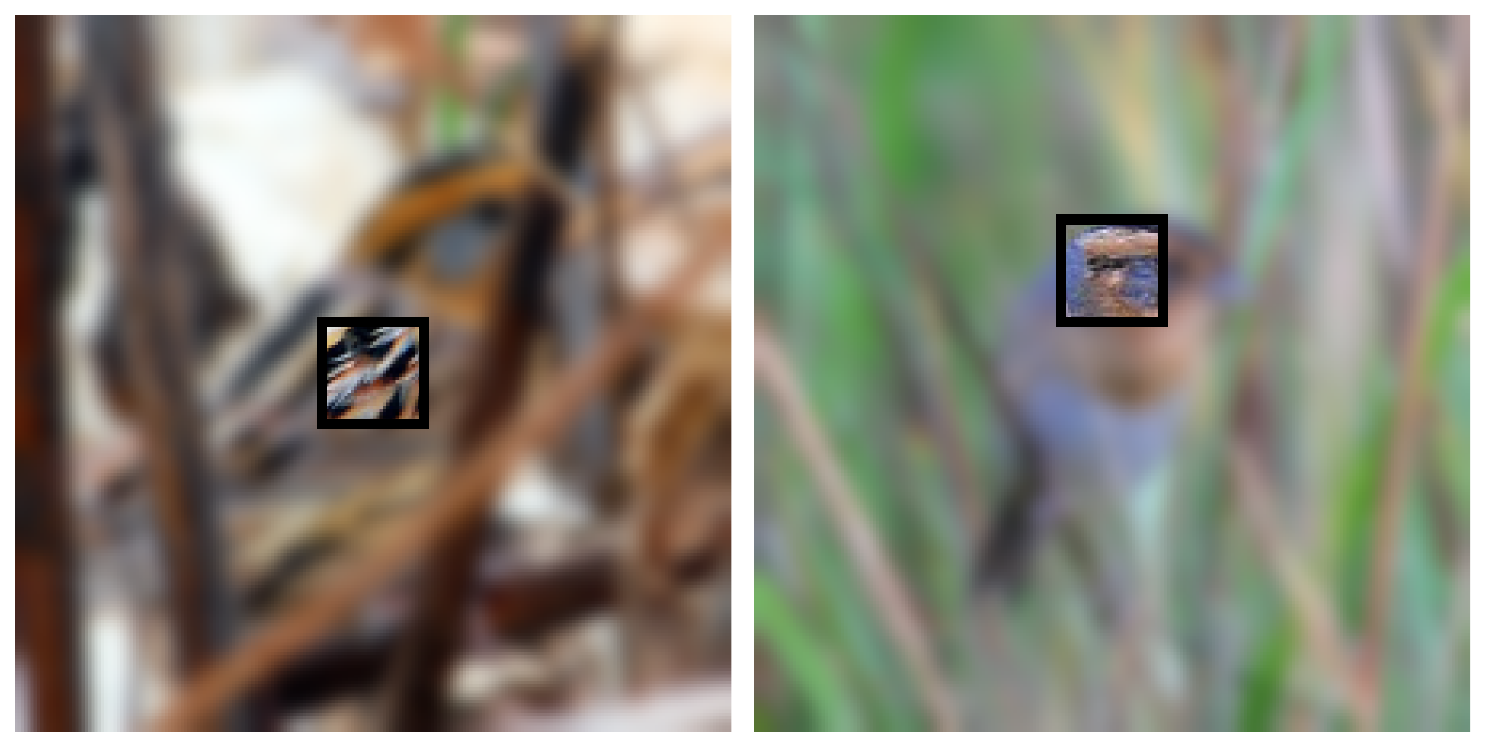}
        \caption{Training image 7; \citet{boettger2023visual}.}
        \label{fig:train_sparrow_7_proposed}
    \end{subfigure}
    \caption{Comparison of testing and training images for user study 2.}
\end{figure}

Study 2 yields overall less clear results than study 1, as the average accuracy is up to \numprint[\text{pp}]{25.71} lower than in study 1, and the average certainty is up to \numprint[\text{pp}]{57.38} lower. The word frequency analysis in \autoref{tab:word_frequency} indicates that participants in this study focused more on particular striped patterns in the areas near the eyes, rather than the color of the wings as in user study 1. These patterns are more easily disrupted by the blur effect: while the wing color in \autoref{fig:study_train1p} is still visible even in the blurred areas, the streaked patterns in \autoref{fig:study_train2p} lose definition outside the highlighted area. Notably, testing image 3, seen in \autoref{fig:test_sparrow} and depicting class \enquote{Beta}, has the lowest average accuracy among the entire user study: none of the participants using the proposed approach classified it correctly, and only 2 out of 6 participants on the existing approach classified it correctly. The very low accuracy on the proposed approach might have been caused by the fact that this testing image prominently displays the wings, yet the explanations of the proposed approach do not edit the wings of class \enquote{Beta} for any of the training images. However, training image 7 does edit the wings of class \enquote{Alpha}, see \autoref{fig:train_sparrow_7_proposed}. This mismatch between the wings being highlighted only for one class might have caused the low accuracy, as training image 7 shows a pattern on the wings that appears similar to that of the testing image. This is in contrast to the existing approach, where \autoref{fig:train_sparrow_7_existing} does not highlight the wings. The participants which classified the testing image correctly frequently noted the area around the eye as an area of influence, and we observe that this area is highlighted in the existing approach's testing images. One of them noted an \enquote{apparent unstreaked nape} as a point of confusion in their explanation. Even though they were able to identify the species by name, this indicates that this particular testing image is unusual for the species. This participant made their decision based on the bill color instead, which less-experienced participants likely did not consider, especially given that the bills were often not highlighted in the training examples.

One participant who chose familiarity \enquote{4} stated that \enquote{General shape is the \#1 important factor that begins all bird [identification] at any skill level past beginner}, which indicates a possible flaw with the approach of feature-based counterfactuals: as they perform local edits, they cannot change the shape of the subject, instead only being able to edit specific parts. However, for beginners at bird identification, a category which likely encompasses much of the population, pointing out particular parts of the image might still prove useful, even if it is not in line with the advanced procedure.

\paragraph{Internal Threats To Validity.} As our approach uses the CUB-200-2011 dataset \citep{wah2011cub}, any errors within the dataset, particularly ones on the semantic parts annotations, would greatly influence our approach's results. Such errors would affect both the semantic parts loss $\mathcal{L}_p$, as well as the KP metrics, and would thus be present both in training as well as during evaluation, making them difficult to detect without manual review. Additionally, our computational experiments determine correlation on data gathered via optimization. Due to this, it is possible that an unrelated hyperparameter is seen as correlated due to the optimization algorithm favoring it when exploiting other hyperparameters. This is particularly possible for the binary hyperparameter $s$, as its $2$ possible values could cause the optimization algorithm to mistakenly determine an impact where there is none. However, we found the overall results consistent across multiple iterations as well as using different models, with $s$ appearing to be either negatively correlated or not strongly correlated. This means that even if the negative correlation would be false, it would then be not strongly correlated, and would thus still not be a viable candidate for further experiments.

Determining the optimal hyperparameters using iterative optimization and confirming them using Spearman correlation can miss local optima if the gradient is too large or if the relationship between a hyperparameter and a metric is not monotonous. As such, there could be a set of hyperparameters that optimize the metrics even further than ours. However, our approach still shows a notable improvement in metric performance, particularly for the KP metrics, even if there might be a set of metrics with even better performance.

While the polling of bird identification experts allowed us to gather in-depth data on their thought process, $3$ out of the $28$ participants were so proficient that they were able to identify the bird species by name in their explanations, and thus answered $100\%$ of the questions correctly. For these participants, the content of the training images was therefore likely irrelevant aside from determining which already identified species is \enquote{Alpha} and which is \enquote{Beta}. It is therefore unclear to which extent their results can be taken into account for this study, as the counterfactual explanations may not have contributed to their high accuracy. This lack of a baseline accuracy also limits the impact of the results, as we do not know with which accuracy participants would distinguish the classes without the explanations. As opposed to the total accuracy, an increase over a given baseline might give a more accurate view of the impact of the explanations. In order to determine baseline data for the distinctness of the classes, further studies could include a baseline study, too. Such a baseline study could choose $10$ random query and distractor images to put aside one another, but not highlight any particular parts of them, instead merely showing the participants which species belongs to class \enquote{Alpha} and which belongs to class \enquote{Beta}, before having them perform the testing task of identifiying the class of ten randomly chosen images. This could then be followed up with the existing study setup, where participants are shown the counterfactual explanations and are asked to classify the testing images once more afterwards.

\begin{figure}[tbp]
    \centering
    \begin{subfigure}{0.45\linewidth}
        \centering
        \includegraphics[width=\linewidth]{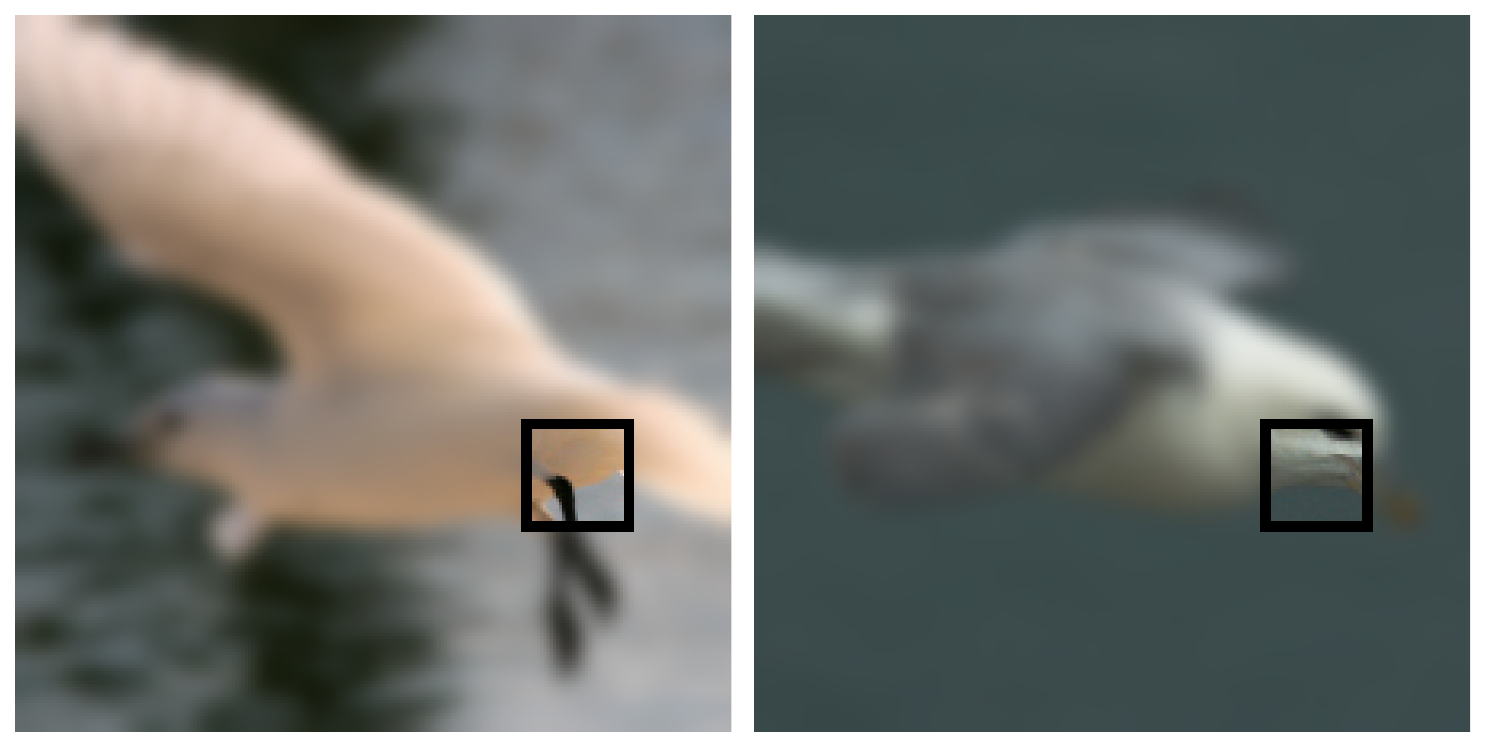}
        \caption{\citet{vandenhende2022making}}
        \label{fig:gull_train_5_existing}
    \end{subfigure}
    \hspace{2em}
    \begin{subfigure}{0.45\linewidth}
        \centering
        \includegraphics[width=\linewidth]{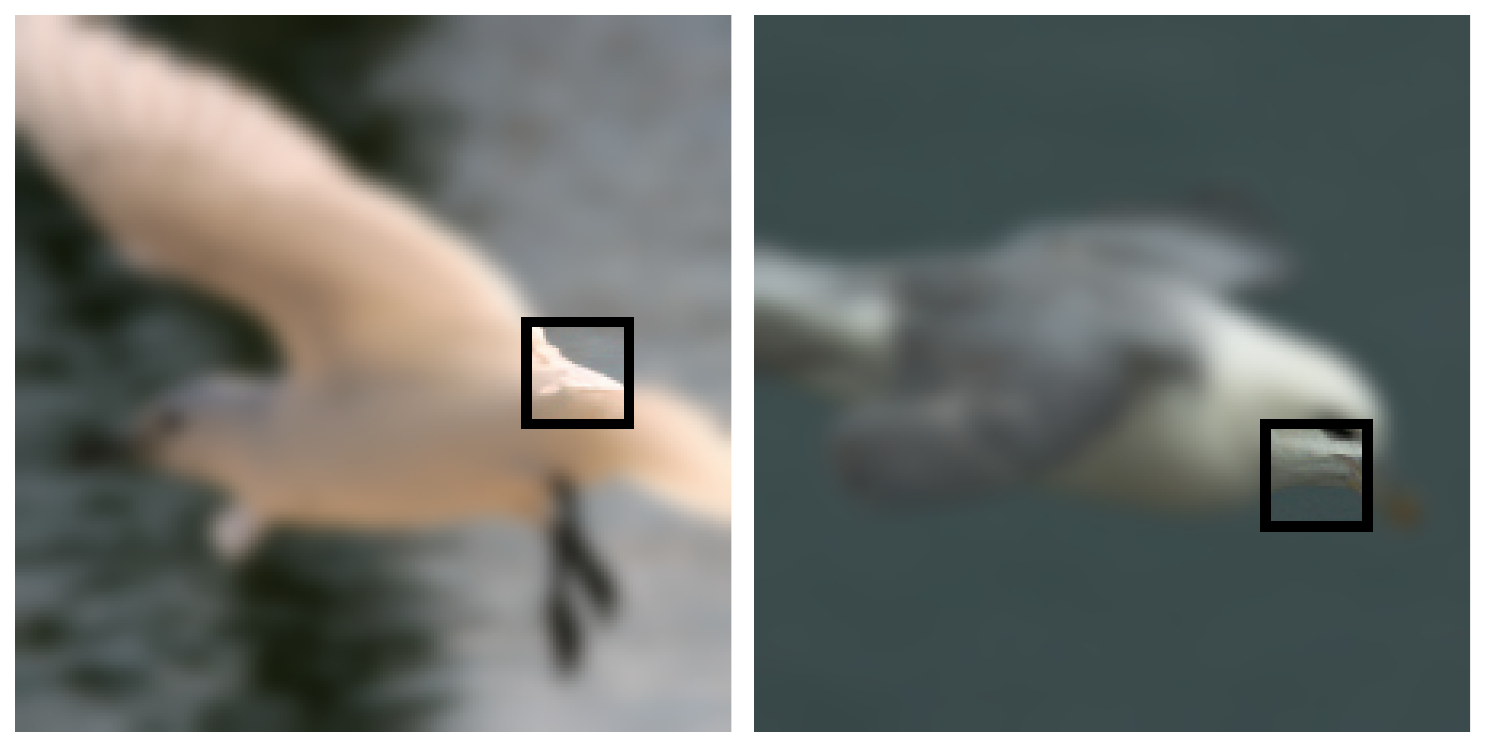}
        \caption{\citet{boettger2023visual}}
        \label{fig:gull_train_5_proposed}
    \end{subfigure}
    \caption{Comparison of training image 6 for user study 1 between the existing approach by \citet{vandenhende2022making} and the proposed approach.}
    \label{fig:gull_train_5}
\end{figure}

The use of ten sets of training images also minimizes the impact of each individual image on the perception of the participants. Individual images can contain nonsensical explanations, such as \autoref{fig:gull_train_5} for both approaches, yet the existing approach still yields a very high accuracy of $95.71\%$. As such, past a certain point, further increases in quality might be obscured due to the high number of training images and human perception to determine the quality and veracity of explanations, and thus discard outliers \citep{zhang2022you}. Alternatively, even nonsensical explanations such as those in \autoref{fig:gull_train_5} can still grant information to participants. In user study 1, the wing color of the birds appears to be a major distinguishing factor, which is visible even through the blurring. Therefore, even if an image contains a nonsensical explanation, participants might still be able to deduce correct information from it.

Additionally, the mismatch between the high metrics performance of the proposed approach in the computational experiments with the poorer performance in the user study indicates a lack of connection between the metrics and human perception. While it is likely not possible to fully model human perception within a set of heuristics, the current approach appears to be lacking in that respect. One limitation of each of the approaches that follow the general approach proposed by \citet{goyal2019counterfactual} is a heavy reliance on the discrete feature grid. While this allows for an explainable approach to counterfactual creation, the keypoint metrics lack accuracy when it comes to modeling semantic part locations, as it quantizes their actual position into one of the feature grid cells. As the dimensions of the feature grid change, the exact cell in which a semantic part is located can change notably. We attempt to avoid this issue in our approach by introducing the distance tolerance hyperparameter $t$, but because the keypoint metrics are unchanged and still use discrete grid cells, $t$ performs poorly in correlation with them. Additionally, the keypoint metrics as well as the semantic parts loss $\mathcal{L}_p$ using the distance tolerance $t$ both assume that a semantic part is only ever located in a single feature cell. However, the physical body parts that each semantic part represents often extend beyond just a single cell. While implementing distance tolerance such as via the hyperparameter $t$ can reduce that issue, as further-off cells can still be influenced by a semantic part, it being only based on the distance assumes a circular shape for each semantic part, which might not be accurate to the physical shape of the body part.

\begin{figure}[tbp]
    \centering
    \begin{subfigure}{0.45\textwidth}
        \centering
        \includegraphics[width=1.0\linewidth]{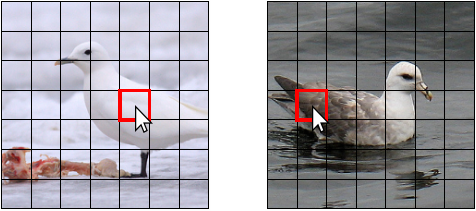}
        \caption{Grid-based selection.}
        \label{fig:futurestudy1}
    \end{subfigure}
    \hfill
    \begin{subfigure}{0.45\textwidth}
        \centering
        \includegraphics[width=1.0\linewidth]{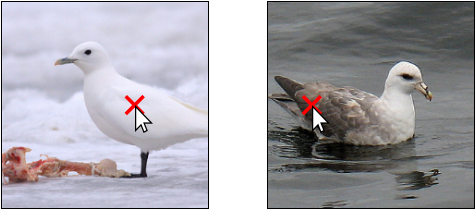}
        \caption{Point-based selection.}
        \label{fig:futurestudy2}
    \end{subfigure}
    \caption{Proposals for possible types of studies that represent the machine task. Study participants would create counterfactual edits based on their perception by selecting areas on each of the birds that are most distinct. If a grid is used, participants would select entire cells, otherwise they would select individual points.}
    \label{fig:futurestudy}
\end{figure}

In the current user study setup, participants are asked to perform classification with the assistance of the generated explanations. However, the human task of classifying bird species is different from the initial machine task of creating explanations, which might limit to which extent the user task can be used to evaluate the machine task. There is a gap in research on comparing human-created counterfactuals and machine-created counterfactuals, particularly visual ones, so it could be worthwhile to match the human task to the machine task to gain insight into how the explanations differ \citep{delaney2023counterfactual,kim2022hive}. To model the human task closer to the machine task, there are two general approaches, as displayed in \autoref{fig:futurestudy}: either the feature grid is still used as a basis for the counterfactuals, in which case users could simply select two cells that they find to be the most distinct between the images, or users instead could select any point on the image. The first approach would keep adherence to the feature grid that is later used for the edits, as well as potentially reducing the number of possible edits by quantizing the choice. However, setting the grid size at this step would make it impossible to change the grid size after the user study's completion, as that data would not be accurately converted between grid sizes. The point-based approach might make it more difficult to determine consensus between the user-created counterfactuals, but would also more easily allow for changes in grid size, as well as still be useful if the grid were to be de-emphasized.

Additionally, there needs to be consideration of the purpose of these explanations, and the distinction between explaining a given machine learning model and explaining reality or the ground truth. When an approach such as the one by \citet{goyal2019counterfactual}, which only uses the classification loss $\mathcal{L}_c$, generates incoherent explanations that do not yield good keypoint metrics, that is seen as something to optimize away. \citet{vandenhende2022making} and us have done so by adding additional loss terms in the semantic consistency loss $\mathcal{L}_s$ and the semantic parts loss $\mathcal{L}_p$. While these approaches increase performance by the metrics and make the explanations more coherent with reality, they also decrease the influence of the model on the explanations, as the impact of $\mathcal{L}_c$ is lessened. Thus, they give more weight to explaining reality using the model and less weight to explaining the model itself. In order to unify explaining reality and explaining the model, the insights we have found could be used to create a model that yields sensible counterfactuals. This could be done by training a model based on how close its counterfactuals are to a ground truth. These ground truth counterfactuals could be taken from user studies, as well. This could lead to a model that might not be inherently explainable, but whose counterfactual explanations would be sensible to humans without adding loss terms that are unrelated to the model.

Lastly, there is a design decision to be made in model creation of whether one wants to model the ground truth or to instead model human perception of the ground truth. \citet{munk2022thick} performed experiments where both human participants and a sentiment model were asked to predict emotional reactions to \emph{Facebook} posts, and found that both human and machine predictions yielded similarly low accuracy: $51\%$ for the machine predictions, and $52\%$ for the human predictions. While there were still notable differences in the predictions, there were also notable overlaps, and the areas in which predictions differed were found to be anthropologically interesting, such as classifying the emotional reactions of black humor or sarcasm. With this in mind, it is possible that using human predictions of counterfactual explanations as a baseline for machine-based counterfactual creation might yield more understandable explanations than using semantic parts metadata. Additionally, such an approach would reduce dependence on semantic parts metadata, though it would bring dependence on human-created counterfactuals. Our approach only focuses on modeling the ground truth and, as such, might not reflect human perception.

\paragraph{External Threats to Validity.} As the proposed approach is reliant on the metadata information from the CUB-200-2011 dataset, we recognize that this impacts the generalizability to other datasets, thus presenting an external threat to validity \citep{subramonyam2023are}. It is not possible to implement the proposed approach on a dataset without semantic parts metadata, and even if another dataset has such metadata or such data is created, it is likely that it would require another iteration of computational experiments to determine optimal hyperparameter values. This is opposed to the existing approach by \citet{vandenhende2022making}, which uses a generalized auxiliary network and can be applied to many datasets.

\begin{table*}[t]
    \centering
    \renewcommand{\arraystretch}{1.45}
    \caption{Demographic statistics of the participants, separated by group.}
    \label{tab:demographics}
    \footnotesize
    \setlength{\tabcolsep}{6pt}
    \begin{tabular}{crcccc} \toprule
        & & \multicolumn{1}{c}{\textbf{University}} & \multicolumn{1}{c}{\textbf{Forums}} & \multicolumn{1}{c}{\textbf{Personal Contact}} & \multicolumn{1}{c}{\textbf{Total}} \\ \cmidrule{3-6}
        & \textbf{Average Age} & 23.9 & 33.3 & 22.0 & 26.8 \\ \midrule
        \multirow{4}{*}{\rotatebox{90}{\textbf{Gender}}} & \cellcolor{lightgray} Male & \cellcolor{lightgray}12 & \cellcolor{lightgray}5 & \cellcolor{lightgray}1 & \cellcolor{lightgray}18 \\
        & Female & 1 & 3 & 1 & 5 \\
        & \cellcolor{lightgray} Non-binary & \cellcolor{lightgray}2 & \cellcolor{lightgray}1 & \cellcolor{lightgray}1 & \cellcolor{lightgray}4 \\
        & Prefer Not to Say & 1 & 0 & 0 & 1 \\ \midrule
        \multirow{3}{*}{\rotatebox{90}{\textbf{Location}}} & \cellcolor{lightgray} Northern Europe & \cellcolor{lightgray}5 & \cellcolor{lightgray}0 & \cellcolor{lightgray}0 & \cellcolor{lightgray}5 \\
        & Western Europe & 11 & 1 & 1 & 13 \\
        & \cellcolor{lightgray} Northern America & \cellcolor{lightgray}0 & \cellcolor{lightgray}8 & \cellcolor{lightgray}2 & \cellcolor{lightgray}10 \\ \midrule
        \multirow{3}{*}{\rotatebox{90}{\makecell[c]{\textbf{Edu-}\\\textbf{cation}}}} & Secondary Education & 4 & 2 & 1 & 7 \\
        & \cellcolor{lightgray} Bachelor's Degree or Equivalent & \cellcolor{lightgray}6 & \cellcolor{lightgray}5 & \cellcolor{lightgray}2 & \cellcolor{lightgray}13 \\
        & Master's Degree or Equivalent & 6 & 2 & 0 & 8 \\ \bottomrule
    \end{tabular}
\end{table*}

As the majority of participants for the user study were contacted either via university e-mail to the Hasso Plattner Institute or specific bird forums, we recognize that there is an inherent selection bias in the group of participants. From the demographics in \autoref{tab:demographics}, we observe that the average ages of the university students and personally contacted participants are comparatively young at $23.9$ and $22.0$, respectively, while the people contacted via bird forums are on average older at $33.3$ years old. There is an overall very strong male lean among the participants, particularly from the group of university participants, where $12$ out of the $16$ participants are male. The locations are also very limited, constrained to only Northern Europe, Western Europe, or Northern America. Each of the university participants listed their location as European, which can be explained with that being the physical location of the university. The bird forums participants, however, are predominantly from Northern America, which might be explained by the user study being sent to English-speaking forums, which likely have a North American bias over more local forums in other languages. Participants are also overall highly-educated, with all of them possessing at least a secondary education and $21$ participants possessing a Bachelor's degree or higher. The presence of a sampling bias can negatively affect to which degree the results of a study can be generalized to populations beyond the one which was sampled. One framework with which to analyze such a bias and its effects is the framework of \emph{WEIRD} (Western, educated, industrialized, rich, democratic) societies \citep{henrich2010weird}. This framework appears to apply to the study's participants: each of them are from a Western country, and only at most $3$ of the $28$ participants do not possess a Bachelor's degree or higher and are not currently pursuing one at a university. However, we took efforts to ensure a diverse range of familiarity with bird classification by reaching out to both participants with little familiarity as well as experts. The limitations of the \emph{WEIRD} participants affect our user study in one particular way: one participant pointed out that the classes presented are \enquote{both birds [they] don't have in [their] area and [are] not super familiar with}. This indicates that participants are more likely to be familiar with bird species that exist in their area, especially given that bird expertise is often gathered via bird watching of native species. The \emph{WEIRD} framework has been criticized from a social lens for under-emphasizing the factor of whiteness that is sometimes implied but not outright stated \citep{clancy2019soylent}, but we believe that the geographical limitations of the original \enquote{Western} in the \emph{WEIRD} framework are an aspect that limits the generalizability of our user study. By polling from only a narrow range of locations, particularly from the university participants which are likely local to the area around the university, we also limit which bird species the participants are familiar with. Bird species from different locations can be very distinct, with even slight changes in habitat impacting the variety of species present \citep{cueto1999determinants,macarthur1961bird}, and urban habitats that are created from industrialization often contain little variety compared to other locations \citep{tu2020different}.

We were only able to contact a low number of people for this study at $28$ participants. Furthermore, due to splitting the participants into four groups, individual questions have received six to nine answers. While the low number of participants allowed us to focus more on the individual explanations and gather information from those, it still negatively influences generalizability and grants an outsized influence to outliers. Additionally, as we only use $2$ out of the $200$ classes in the dataset, the user study is also not easily generalizable to the dataset classes which were not used in the study. While the selection process of only using training images which are sufficiently different between the approaches leads to distinct results between them and allows us to focus on the differences between them, it also makes a comparison of the results of our study with more general studies difficult, as the sampling is different.

\section{Conclusions}\label{sec:conclusions}

In our work, we have created an explainable counterfactual creation approach using the semantic parts metadata of the dataset which outperforms the existing work in computational experiments on the CUB-200-2011 dataset \citep{wah2011cub}. The main contribution is the semantic parts loss $\mathcal{L}_p$, which expands on the existing counterfactual creation approaches by \citet{goyal2019counterfactual} and \citet{vandenhende2022making}. To optimize for this loss term, we also added new hyperparameters $\lambda_2$ (the weight for the semantic parts loss), $t$ (a distance tolerance to expand the influence of a semantic part to further features), and $s$ (to simplify semantic parts). Using computational experiments to determine the correlation of hyperparameters with a set of metrics, we found that the $\lambda_2$ and $t$ are viable hyperparameters. We determined that the weight term $\lambda_1$ for the semantic consistency loss $\mathcal{L}_s$, which was introduced by \citet{vandenhende2022making}, has only negative or no correlation with the established metrics, the number of edits as well as keypoint accuracy. We determined the hyperparameter configuration $\lambda_2 = 0.51, \ t = 0.09$ to outperform the existing approach by \citet{vandenhende2022making} by $0.1$ average edits, as well as by over \numprint[\text{pp}]{7.3} in the keypoint metrics for edits containing a semantic part and over \numprint[\text{pp}]{17.7} in keypoint metrics for edits on the same semantic part. In addition to the proposed approach, we also performed a user study on 28 participants to compare the existing and proposed approaches w.r.t. human perception. This study replicates the user study setup from \citet{vandenhende2022making}, but uses only such images from the dataset that are explained differently between the approaches. Overall, we created an approach to create counterfactual explanations, which is in itself explainable, that outperforms the existing work on computational experiments but does not appear to show merits on the user study. This indicates that the metrics do not accurately model human perception, possibly due to overfitting to the semantic parts data.

One possibility for future work is to improve on the external threats to validity stemming from the lack of generalizability. This could be done by seeking out other datasets with similarly-structured semantic parts metadata to that of the CUB-200-2011 dataset, or creating such metadata for another existing dataset. Further studies with more participants or a higher number of semantic classes could also help to gain more generally applicable results. Additionally, such studies would allow for testing alternative loss functions or methods for selecting distractor images and evaluating their merit. Regarding the internal threats to validity, a distance-based keypoint metric, as opposed to the current quantized calculations, could help in decreasing the reliance on the feature grid. This could be accomplished by scaling the keypoint metrics as seen in \autoref{eq:nearkp} and \autoref{eq:samekp} based on distance between the semantic part and the nearest feature cell instead. In order to determine optimal distances for each distinct body part and its shape, a more accurate distance value could be used. It might be possible to use machine learning approaches to determine these distance values. This could improve the keypoint accuracy as well as the distance tolerance $t$. Overall, we believe that there is much room for new experiments in the user study and the approach itself. Importantly, to better determine the true impact of explanations on human perception, a baseline user study without explanations is necessary. Alternatively, a human task that is closer to the machine task might yield results that are more directly transferable to the computational approach. We believe that by building up a ground-truth dataset of human-created counterfactuals, it is possible to more effectively test counterfactuals against user study data.

\section*{Declarations}

\subsection*{Data availability statement}

The code and gathered data from this project are available in its GitHub repository.\footnote{\href{https://github.com/florenceboettger/visual-counterfactuals}{https://github.com/florenceboettger/visual-counterfactuals}}

\subsection*{Research involving humans and/or animals}

The user studies that were performed as part of this work involved human participants. The responses were pseudonymized before being processed.

\subsection*{Informed consent}

Participants in the user studies were informed that their answers were to be used in scientific research.

\printbibliography

\end{document}